\pdfoutput=1
\documentclass[10pt,twocolumn,letterpaper]{article}

\usepackage[pagenumbers]{cvpr}      %

\definecolor{cvprblue}{rgb}{0.21,0.49,0.74}
\usepackage[pagebackref,breaklinks,colorlinks,allcolors=cvprblue]{hyperref}
\usepackage[utf8]{inputenc} %
\usepackage{CJKutf8} %
\usepackage{mathrsfs}
\usepackage{amsmath}
\usepackage{bm}
\usepackage{multirow}
\usepackage{bbding}
\usepackage{tcolorbox}
\tcbuselibrary{breakable}
\usepackage{multicol} %
\newtcolorbox{vlmprompt}[1]{breakable, colback=black!3, colframe=black!65, coltitle=white, fonttitle=\bfseries\footnotesize, title={#1},
  boxrule=0.4pt, arc=1.5pt, left=4pt, right=4pt, top=3pt, bottom=3pt, fontupper=\footnotesize,
  before upper={\setlength{\parindent}{0pt}\setlength{\parskip}{0.6pt}\setlength{\columnsep}{12pt}\frenchspacing\rightskip=0pt plus 2em\relax}}
\newcommand{\vlmpart}[1]{\par\addvspace{4pt}{\footnotesize\bfseries #1}\par\addvspace{1.5pt}}
\usepackage{colortbl}

\usepackage{caption}
\usepackage{float} %
\usepackage{colortbl}
\usepackage{makecell}

\definecolor{rred}{RGB}{245, 152, 153}
\definecolor{oorange}{RGB}{253, 205, 154}

\usepackage{hyperref}
\hypersetup{
colorlinks,
linkcolor={red},
urlcolor={purple}
}

\def\confName{CVPR}
\def\confYear{2027}

\title{CompSteer: Controllable Video Compositing \\ via Spatiotemporal Interaction Maps}

\author{
Peiqing Yang$^{1,*}$ \quad Yijun Li$^{2,\dagger}$ \quad Qing Liu$^2$ \quad Soo Ye Kim$^2$ \quad Tianyu Wang$^2$\\
Yuqian Zhou$^2$ \quad Shaoteng Liu$^2$ \quad Zhe Lin$^2$ \quad Shangchen Zhou$^3$ \quad Chen Change Loy$^{1,\ddagger}$\\[3pt]
{\small $^1$S-Lab, Nanyang Technological University \quad $^2$Adobe Research \quad $^3$Imperial College London}\\[2pt]
{\footnotesize\href{https://pq-yang.github.io/projects/CompSteer/}{\texttt{https://pq-yang.github.io/projects/CompSteer/}}}
}

\begin{document}
\addtocontents{toc}{\protect\setcounter{tocdepth}{-1}}

\twocolumn[{%
\renewcommand\twocolumn[1][]{#1}%
\vspace*{-4mm}
\maketitle
\vspace{-11mm}
\begin{center}
    \centering
    \includegraphics[width=\linewidth]{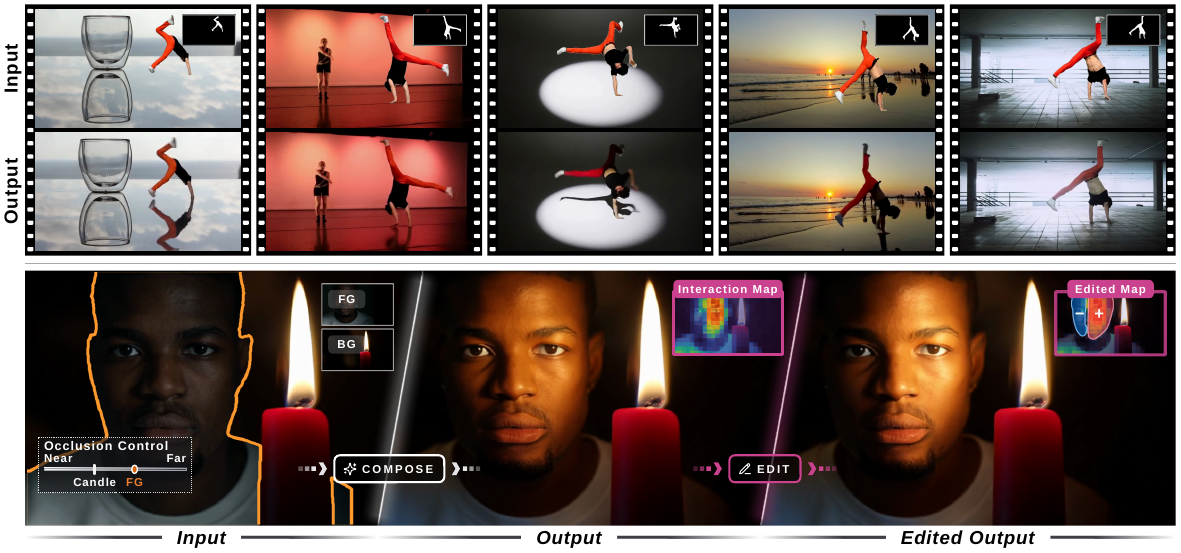}
    \vspace{-6mm}
    \captionof{figure}{Our \textbf{\textit{CompSteer}} composites a foreground (FG) video into a background (BG) video in a plausible and temporally consistent manner, and supports fine-grained editing of the result.
    \textit{Top:} The same FG is composited into five BGs with diverse FG-BG photometric interactions, \ie, jointly adapting the FG lighting and synthesizing FG-induced effects (\eg, shadow or reflection) according to the BG.
    \textit{Bottom:} Our method first takes a rough composite with depth-based occlusion control (visible FG region outlined in orange) and outputs the result along with a spatiotemporal interaction map (SIM) indicating where and how much the rough composite is changed. The SIM then serves as an optional editing interface for users to tweak the result by painting strokes to decrease ($-$) or increase ($+$) the interaction in chosen regions, which is turned into a plausible new composite, \eg, a stronger lighting contrast on the face.
    \textbf{(Zoom-in for best view)
    }
    } \vspace{1mm}
    \label{fig:teaser}
\end{center}
}]
\begingroup\renewcommand{\thefootnote}{\fnsymbol{footnote}}\footnotetext[1]{Work done during an internship at Adobe Research}\footnotetext[2]{Project lead\quad\textsuperscript{\ddag}Corresponding author}\endgroup

\newlength{\mainOrigTextFloatSep}
\newlength{\mainOrigDblTextFloatSep}
\setlength{\mainOrigTextFloatSep}{\textfloatsep}
\setlength{\mainOrigDblTextFloatSep}{\dbltextfloatsep}
\setlength{\dbltextfloatsep}{8pt plus 2pt minus 2pt}
\begin{abstract}
Video compositing aims to seamlessly integrate foreground (FG) and background (BG) footage captured under different conditions. Achieving realistic composites requires modeling bidirectional FG-BG photometric interactions: the BG lighting determines how different parts of the FG appear, while the FG induces effects such as shadows and reflections on the BG. Existing methods often focus on one direction or implicitly rely on generative priors, without explicitly modeling or controlling these interactions. We propose CompSteer, a unified framework for temporally coherent video compositing that learns and controls these interactions through a shared representation, the spatiotemporal interaction map (SIM). This continuous-valued map characterizes where and how much a rough composite should change, spanning both the FG and its effect regions. SIM serves two complementary roles: (i) it provides auxiliary supervision to guide interaction learning while preserving unrelated content, and (ii) enables fine-grained editing by allowing users to locally adjust interaction strengths after generation. We construct bidirectional training pairs from real videos and establish a real-world benchmark covering both directions, coupled with an evidence-based, ground-truth-free evaluation protocol. Extensive experiments show that CompSteer outperforms general-purpose video editing models and specialized compositing methods, while enabling fine-grained control over compositing results.

\end{abstract}    
\section{Introduction}
\label{sec:intro}

Film and video production often cannot capture a desired scene directly: the location may be hazardous, too costly, or nonexistent. The foreground (FG) and background (BG) footage are thus captured or rendered separately, under different conditions. Camera motion can be matched via motion-control rigs, but lighting, shadows, reflections, and other effects diverge across space and time, breaking the illusion of a single shot. Bridging this gap is the task of compositing~\cite{over,compositing}: harmonizing FG and BG so they appear to belong to the same scene. In practice, compositors key, track, and manually create effects across frames, spending hours to days per shot. This motivates our goal: an automatic and controllable video compositing framework.

\begin{figure}[!t]
\begin{center}
    \vspace{-0mm}
    \includegraphics[width=\linewidth]{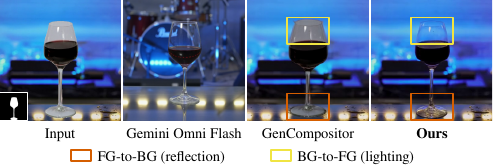}
    \vspace{-6mm}
    \caption{\textbf{Limitations of existing methods.} (1) FG-to-BG: the video editing model Gemini Omni Flash~\cite{google2026geminiomniflash} adds the reflection but alters the BG. (2) BG-to-FG: the compositing model GenCompositor~\cite{gencompositor} only darkens the whole glass instead of letting the blue light through. CompSteer handles both interactions while preserving scene content.}
    \vspace{-8mm}
\label{fig:motivation}
\end{center}
\end{figure}

Realizing such automation surfaces several major challenges, which we characterize as \textit{bidirectional FG-BG interactions} in the photometric rather than physical sense. \textit{(1) FG-to-BG}: the inserted FG should induce secondary effects consistent with the BG, \eg, a shadow or reflection with the correct shape, position, and intensity, while keeping the rest of the BG unchanged. This is where general-purpose video editing models~\cite{google2026geminiomniflash,kling2026omni,runwayaleph2,vace,anyv2v} tend to fail: they synthesize a result that implicitly balances FG and BG appearance, altering the BG even when the text prompt asks to keep it (\cref{fig:motivation}).
\textit{(2) BG-to-FG}: conversely, the BG's lighting direction, intensity, and color should determine how different parts of the FG appear, often requiring spatially varying changes to its original appearance.
This is where existing compositing models~\cite{gencompositor,flexcomposer,pai} tend to fall short: they learn the FG adaptation implicitly, typically falling back to a global color adjustment (\cref{fig:motivation}).
Beyond spatial plausibility, both directions must also remain consistent over time: the induced effects should evolve with the FG motion, and the FG lighting should follow the temporal changes of the BG lighting rather than those of its source video.

Moreover, even a model that produces plausible composites should allow users to edit its output: a result may already be largely satisfactory yet slightly off in some \textit{local attribute}, such as regional lighting intensity (\cref{fig:teaser}), and neither re-sampling nor rewriting the text prompt can reliably achieve the desired change (\cref{fig:qualitative_sim_edit}). Therefore, an effective framework must keep users in the loop, with explicit, fine-grained controls to refine the composite locally.

To address these challenges, we propose \textit{CompSteer}, a video compositing framework that explicitly models bidirectional FG-BG interactions and lets users steer them. Our key insight is that both FG-to-BG effects and BG-to-FG lighting can be characterized by where and how much a rough composite needs to change. Based on this observation, we introduce a \textit{spatiotemporal interaction map (SIM)}, a continuous-valued map that measures the magnitude of these changes at each pixel and frame. By spanning both the FG and its effect regions on the BG, SIM provides a shared representation for learning and controlling the interactions: it serves as (i) \textit{auxiliary supervision}  during training and (ii) an \textit{interface for fine-grained editing} during inference.

\noindent\textit{Auxiliary Supervision -} During training, predicting SIM alongside the output explicitly guides the model on where and how much to change the rough composite, while preserving unrelated content. Unlike a binary region mask, SIM also models the magnitude of the required changes, providing richer guidance for learning interactions of varying strengths across space and time.

\noindent\textit{Interface for Fine-grained Editing -} At inference, our model outputs the composite result along with its SIM, on which users can paint to locally strengthen or weaken the interactions. A lightweight SIM editor then injects these edits into the generation, yielding an edited composite that follows the edited SIM, while leaving the rest intact.

As existing harmonization~\cite{hyoutube,harmovid} and effect~\cite{over++,miao2026rose} datasets each cover only one direction of interaction, we further construct bidirectional training pairs from real videos by relighting the FG and removing its BG effects. For evaluation, we build a real-world benchmark covering both directions, together with an \textit{evidence-based}, \textit{ground-truth-free} VLM protocol that assesses interaction quality, boundary integration, content fidelity, and temporal consistency.

Our main contributions are summarized as follows:

\begin{itemize}
\item We present \textit{CompSteer}, a video compositing framework that explicitly models bidirectional FG-BG interactions for plausible and temporally coherent video compositing.

\item We introduce SIM, a continuous map of where and how much a rough composite should change, which improves interaction learning as auxiliary supervision and enables fine-grained editing during inference.

\item We construct bidirectional training pairs from real videos and establish a real-world benchmark with an evidence-based, ground-truth-free VLM evaluation protocol. 
\end{itemize}

\noindent Together, these contributions enable CompSteer to outperform both general-purpose video editing models and specialized compositing models, while also allowing users to refine the compositing result with fine-grained controls.

\section{Related Work}
\label{sec:related}

\noindent\textbf{Video Compositing.}
Generative models are now widely used for video compositing.
For BG-to-FG adaptation, video harmonization methods~\cite{hyoutube,huang2020vh,ke2022harmonizer,xiao2024tsa,vtt} mainly shift the global color of the FG.
Relighting methods further adapt the FG lighting to the BG with diffusion priors, either for portraits~\cite{harmovid,idv2v} or for general objects~\cite{iclight,lightavideo,livelight2026,gao2025flowportal}.
For FG-to-BG effects, Over++~\cite{over++} generates shadows, reflections, and other effects of a composited FG on the BG, optionally within a binary mask, while leaving the FG unchanged.
Recently, compositing methods have emerged to jointly learn both directions, \eg, FG lighting and shadows~\cite{pai,flexcomposer,gencompositor}.
However, focusing on motion control, \eg, FG trajectories~\cite{gencompositor,flexcomposer}, point tracks~\cite{gowiththetrack}, BG camera motion~\cite{pai}, and affordance-aware placement~\cite{kara2026stm}, they learn the interactions only implicitly, without explicit supervision during training or fine-grained control after generation.

\noindent\textbf{Video Editing with Diffusion Models.}
Benefiting from video diffusion models~\cite{kong2024hunyuanvideo,wan2025,yang2025cogvideox}, general-purpose video editing models can be applied to compositing in several ways.
Mask-guided models~\cite{vace,bian2025videopainter,zhang2024avid} require an edit mask covering not only the FG but also its effect regions on the BG, which are unknown before generation and impractical to specify manually.
Although first-frame-guided models~\cite{anyv2v,ouyang2024i2vedit,fan2024videoshop,genprop} can composite the first frame with image editing models, the propagated FG can hardly adapt to temporal changes of the BG, \eg, varying lighting.
Other models~\cite{insv2v,ditto,ju2026editverse,minimax2026h3}, including the latest commercial ones~\cite{google2026geminiomniflash,kling2026omni,runwayaleph2,bytedance2026seedance25}, directly edit the rough composite.
Not designed for compositing, they often fail to adapt the FG lighting or produce effects consistent with the BG, and may alter unrelated content.
In contrast, our model is specifically designed for video compositing, which generates the effects with the FG mask only, adapts the FG lighting to the BG over time, and explicitly learns via SIM where and how much to change the rough composite.

\noindent\textbf{Effect-aware Object Removal.}
Object removal, the reverse task of compositing, has evolved from inpainting the object region~\cite{zhou2023propainter,li2025diffueraser} to also removing its effects, \eg, shadows and reflections~\cite{winter2024objectdrop,objectclear,miao2026rose,fu2026EffectErase,svor}, and even its physical interactions with other objects~\cite{motamed2026void}.
Omnimatte methods~\cite{lu2021omnimatte,genomnimatte} similarly associate objects with their effects by decomposing a video into layers.
In this work, we leverage effect-aware object removal to construct bidirectional training pairs from real videos.
To guide the removal, some methods predict a binary object-effect mask~\cite{objectclear,miao2026rose,fu2026EffectErase} that indicates the regions to be restored.
Unlike the binary object-effect mask, our SIM is tailored for compositing in two aspects: (1) it treats the FG as a region to be adapted rather than erased, and (2) it takes continuous values to measure how much each region should change.

\section{Methodology}
\label{sec:method}

\begin{figure*}[th]
\begin{center}
    \vspace{-3mm}
    \includegraphics[width=\linewidth]{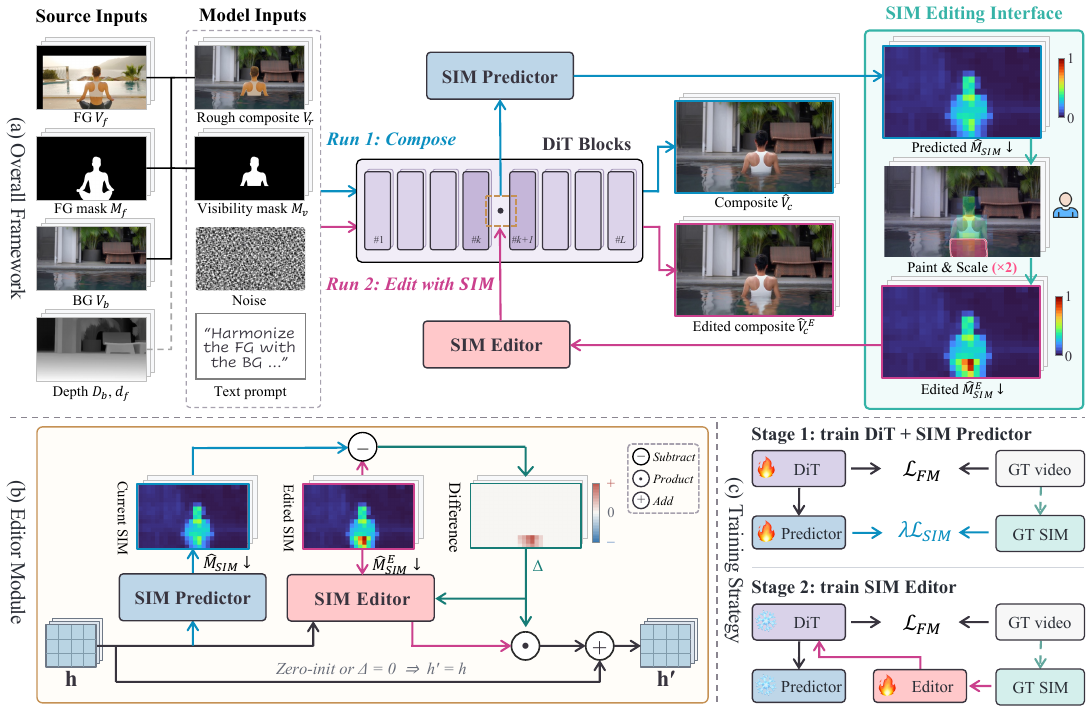}
    \vspace{-6mm}
    \caption{\textbf{Framework of CompSteer.} 
    (a) Our model composites the FG into the BG (Run 1), coupled with a SIM predictor estimating the SIM from the hidden features $\mathbf{h}$. 
    After users apply edits to the SIM, the model is re-run with the same inputs and initial noise (Run 2), where a SIM editor writes the edited SIM back into $\mathbf{h}$, leading to an edited composite consistent with the edited SIM.
    (b) The editor gates its update by the difference $\Delta$ between the edited and current SIMs, which indicates where and how much the interaction still needs to change, leaving $\mathbf{h}$ unchanged where $\Delta = 0$.
    (c) Stage~1 jointly trains the DiT and the SIM predictor with $\mathcal{L}_{FM}$ and $\mathcal{L}_{SIM}$. Stage~2 freezes both and trains the editor with $\mathcal{L}_{FM}$ only, using the GT SIM as the edited SIM.}
    \vspace{-4mm}
\label{fig:framework}
\end{center}
\end{figure*}

As illustrated in Fig.~\ref{fig:framework}, we composite an FG video $V_f$ into a BG video $V_b$, modeling both BG-to-FG appearance adaptation and FG-to-BG effects. Given a visibility mask $M_v$, the rough composite is
\begin{equation}
V_r = M_v \odot V_f + (1-M_v) \odot V_b,
\end{equation}
where $\odot$ denotes element-wise multiplication. By default, $M_v$ is the FG mask $M_f$ obtained by video segmentation~\cite{carion2026sam3}. For optional depth-based occlusion control, we use estimated BG depth $D_b$~\cite{da3} and user-specified FG depth $d_f$:
\begin{equation}
M_v = M_f \odot \mathbb{I}(D_b \geq d_f),
\end{equation}
where $\mathbb{I}(\cdot)$ is the indicator function. Conditioned on $V_r$, $M_v$, and a text prompt $c$, our model aims to generate a temporally coherent composite $V_c$ with BG-consistent FG lighting, FG-induced shadows or reflections, and seamless boundaries, while preserving unaffected content. 

In the following sections, we first define the SIM (Sec.~\ref{subsec:sim}), followed by its two roles in learning and controlling FG-BG interactions: (i) \textit{auxiliary supervision} during training (Sec.~\ref{subsec:aux_train}), and (ii) an \textit{interface for fine-grained editing} after generation (Sec.~\ref{subsec:edit}).

\subsection{Spatiotemporal Interaction Map}
\label{subsec:sim}
To capture the spatiotemporally varying strength of FG-BG interactions, we define a continuous SIM as the magnitude of change from $V_r$ to the target composite $V_c$:
\begin{equation}
M_{SIM} = |V_c - V_r| \in [0,1]^{T\times H\times W},
\label{eq:sim}
\end{equation}
where the absolute RGB difference is averaged across channels. Unlike binary object-effect masks~\cite{objectclear,miao2026rose,fu2026EffectErase} that indicate the regions to be restored, SIM measures how much both the FG and its effect regions should change (Fig.~\ref{fig:qualitative_sim_edit}). It specifies the change magnitude rather than its sign or color, which the model infers from context.

\label{subsec:aux_train}
\noindent\textbf{Auxiliary Supervision.}
During training, paired data (Sec.~\ref{sec:data_curation}) provide the ground-truth (GT) SIM $M_{SIM}=|V_{gt}-V_r|$. A linear SIM predictor reads the hidden features $\mathbf{h}\in\mathbb{R}^{N\times D}$ output by the $k$-th DiT block (Fig.~\ref{fig:framework}(a)):
\begin{equation}
\hat{M}_{SIM}{{\downarrow}} = \mathrm{Sigmoid}\big(\mathrm{Linear}(\mathrm{LN}(\mathbf{h}))\big),
\end{equation}
where $\mathrm{LN}$ denotes LayerNorm, $N=T_p\times H_p\times W_p$ is the token count, and $D$ is the feature dimension. We average-pool the GT SIM to $M_{SIM}{\downarrow}\in[0,1]^{T_p\times H_p\times W_p}$ to match the token resolution. We then supervise the prediction with an $\ell_1$ loss alongside the flow matching loss $\mathcal{L}_{FM}$~\cite{lipman2022fm}:
\begin{equation}
\begin{aligned}
\mathcal{L}_{SIM} &= \big\|\hat{M}_{SIM}{\downarrow} - M_{SIM}{\downarrow}\big\|_1,\\
\mathcal{L} &= \mathcal{L}_{FM} + \lambda\,\mathcal{L}_{SIM},
\end{aligned}
\end{equation}
where $\lambda$ weights SIM supervision.
In Stage 1, the DiT and SIM predictor are trained jointly (Fig.~\ref{fig:framework}(c)), so that $\mathcal{L}_{SIM}$ also guides the preceding DiT blocks to identify interaction-related changes while preserving the original content. At inference, the SIM predicted alongside the composite serves as the editing interface, and its per-step estimates provide feedback for the SIM editor trained in Stage 2 (Sec.~\ref{subsec:edit}).

\subsection{SIM-guided Controllable Editing}
\label{subsec:edit}

The SIM predictor reads the interaction strength from $\mathbf{h}$ but cannot change it. We thus introduce a lightweight SIM editor that writes a user-edited SIM back into $\mathbf{h}$, driven by its difference from the current SIM.

\begin{figure*}[!t]
\begin{center}
    \vspace{-3mm}
    \includegraphics[width=\linewidth]{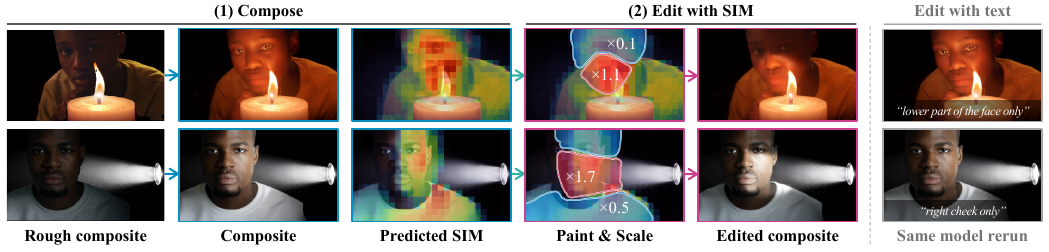}
    \vspace{-7mm}
    \caption{
    \textbf{Interactive editing with SIM.} (1) Compose: Our model generates the composite $\hat{V}_c$ coupled with the SIM prediction from the rough composite $V_r$. (2) Edit with SIM: The user paints on the SIM to decrease (blue) or increase (red) the interaction in chosen regions, and the model is re-run with the same inputs and initial noise, which changes only the painted regions in the painted direction. In contrast, re-running with a region-specific text prompt barely changes the result, lacking fine-grained control. \textbf{(Zoom-in for best view)}
    }
    \vspace{-4mm}
\label{fig:qualitative_sim_edit}
\end{center}
\end{figure*}

\noindent\textbf{Difference-gated Editor.}
At each denoising step, given an edited SIM $\hat{M}_{SIM}^{E}{\downarrow}$, we compute its difference from the current SIM (Fig.~\ref{fig:framework}(b)):
\begin{equation}
\Delta=\hat{M}_{SIM}^{E}{\downarrow}-\mathrm{sg}\big(\hat{M}_{SIM}{\downarrow}\big),
\end{equation}
where $\mathrm{sg}$ denotes stop-gradient. The editor then applies a residual update to $\mathbf{h}$:
\begin{equation}
\mathbf{h}'=\mathbf{h}+\Delta\odot f_e\big(\mathbf{h},\hat{M}_{SIM}^{E}{\downarrow},\Delta,\sigma\big),
\end{equation}
where $\sigma$ is the current noise level. The lightweight $f_e$ fuses inputs in a low-dimensional space and uses a 3D convolution for spatiotemporal context, with a zero-initialized~\cite{controlnet} output layer. Gated by $\Delta$, the update leaves $\mathbf{h}$ unchanged where $\Delta=0$. As the current SIM is re-estimated at every step, $\Delta$ tracks the remaining edit, forming a feedback loop over denoising rather than one-shot adjustment.

\noindent\textbf{Learning the Editor.}
Training the editor requires edited SIMs paired with edited composites, which do not naturally exist, but we could readily derive such pairs from the Stage-1 model. Its prediction $\hat{V}_c$ usually deviates from $V_{gt}$, so $V_{gt}$ and its GT SIM $M_{SIM}{\downarrow}$ can be viewed as an edited version of $\hat{V}_c$ and its predicted SIM $\hat{M}_{SIM}{\downarrow}$. In Stage 2, we freeze the DiT and SIM predictor and train only the editor with $\mathcal{L}_{FM}$, setting $\hat{M}_{SIM}^{E}{\downarrow}=M_{SIM}{\downarrow}$ (Fig.~\ref{fig:framework}(c)). As the SIM predicted from the noisy input can be lower or higher than the GT SIM, the editor learns to both increase and decrease interactions. This setting matches inference, where the editor also starts from the model's own prediction, but with a user-edited SIM as the target (see details in Suppl.).

\noindent\textbf{Interactive Editing.}
On the SIM predicted in Run 1 (Fig.~\ref{fig:qualitative_sim_edit}), users paint strokes to decrease or increase interactions with non-overlapping stroke masks $S_d,S_i$ and multipliers $\alpha_d\in[0,1]$, $\alpha_i\geq1$. At token resolution, we construct
\begin{equation}
A = 1-(1-\alpha_d)\,\mathrm{Pool}(S_d)-(1-\alpha_i)\,\mathrm{Pool}(S_i).
\end{equation}
The per-step edited SIM is
\begin{equation}
\hat{M}_{SIM,t}^{E}{\downarrow} = \mathrm{clip}\big(A\odot\hat{M}_{SIM,t}{\downarrow},\,0,\,1\big).
\end{equation}
We replay denoising from the original inputs and initial noise, using the stored per-step SIM predictions to define the edited SIMs. Unlike simple pixel blending, feature-space correction can weaken FG adaptation without restoring pasted boundaries, or strengthen BG-consistent effects without introducing additional artifacts (\cref{fig:ablation_sim_edit}).

\section{Dataset and Evaluation}
\label{sec:dataset}
Existing datasets either cover only one direction of FG-BG interaction~\cite{hyoutube,harmovid,over++,miao2026rose} or are not publicly available~\cite{flexcomposer,pai}. Meanwhile, conventional evaluation focuses on visual quality rather than interaction quality. We therefore construct bidirectional training data from real videos with an automatic pipeline (Sec.~\ref{sec:data_curation}) and a real-world benchmark with evidence-based VLM evaluation (Sec.~\ref{subsec:evaluation}).

\begin{table*}[t!]
\begin{center}
\vspace{-4mm}
\caption{
    Quantitative comparisons on 50 DAVIS videos~\cite{davis} with reference-based evaluation of FG-to-BG effects.
    The best and second-best results are marked in \colorbox{rred}{\underline{red}} and \colorbox{oorange}{orange}, respectively.
    $\dag$ indicates methods that require an edited first frame as a reference, for which we use the first frame of the ground-truth video~\cite{over++}.
    }
\label{tab:quantitative}
\vspace{-2mm}
\renewcommand{\arraystretch}{1.1}
\renewcommand{\tabcolsep}{7pt}
\resizebox{\textwidth}{!}{
\begin{tabular}{l l *{6}{>{\centering\arraybackslash}p{49.00pt}}}
\toprule
\multirow{2}{*}{\textbf{Type}} &
\multirow{2}{*}{\textbf{Method}} &
  \multicolumn{4}{c}{\textbf{Image-level}} &
  \multicolumn{2}{c}{\textbf{Video-level}} \\
\cmidrule(lr){3-6} \cmidrule(lr){7-8}
 & &
  PSNR$\uparrow$ &
  SSIM$\uparrow$ &
  LPIPS$\downarrow$ &
  CLIP$\uparrow$ &
  FVD$\downarrow$ &
  VMAF$\uparrow$ \\
\midrule
\multirow{3}{*}{\textit{Video Editing}} &
AnyV2V$^{\dag}$~\cite{anyv2v} &
  16.32 &
  0.4017 &
  0.4359 &
  0.7748 &
  915.4 &
  26.99 \\
 &
VACE~\cite{vace} &
  19.64 &
  0.6717 &
  0.3396 &
  0.9100 &
  593.1 &
  \colorbox{oorange}{45.07} \\
 &
MiniMax H3~\cite{minimax2026h3} &
  20.33 &
  0.5493 &
  \colorbox{oorange}{0.2095} &
  0.9099 &
  \colorbox{oorange}{154.4} &
  34.97 \\
\midrule
\multirow{3}{*}{\textit{Expert}} &
Over++~\cite{over++} &
  \colorbox{oorange}{23.51} &
  0.6965 &
  0.3020 &
  0.9185 &
  175.3 &
  38.61 \\
 &
GenCompositor~\cite{gencompositor} &
  21.66 &
  \colorbox{oorange}{0.7095} &
  0.2368 &
  \colorbox{oorange}{0.9239} &
  266.4 &
  36.06 \\
 &
\textbf{Ours} &
  \colorbox{rred}{\underline{24.22}} &
  \colorbox{rred}{\underline{0.7163}} &
  \colorbox{rred}{\underline{0.1453}} &
  \colorbox{rred}{\underline{0.9388}} &
  \colorbox{rred}{\underline{129.2}} &
  \colorbox{rred}{\underline{52.00}} \\
\bottomrule
\multicolumn{8}{l}{\rule{0pt}{2.6ex}} \\
\end{tabular}
}
\end{center}
\vspace{-6mm}
\end{table*}
\begin{table*}[t!]
\begin{center}
\vspace{-4mm}
\caption{
    Quantitative comparisons on our real-world benchmark (Sec.~\ref{subsec:evaluation}) covering both directions of interaction, with evidence-based, ground-truth-free evaluation by Gemini 3.8 Flash~\cite{google2026gemini38flash}.
    The best and second-best results are marked in \colorbox{rred}{\underline{red}} and \colorbox{oorange}{orange}, respectively.
    }
\label{tab:quantitative_vlm}
\vspace{-3mm}
\renewcommand{\arraystretch}{1.0}
\renewcommand{\tabcolsep}{9.95pt}  %
\resizebox{\textwidth}{!}{
\begin{tabular}{l l ccccc}
\toprule
\multirow{2}{*}{\textbf{Type}} &
\multirow{2}{*}{\textbf{Method}} &
  \multicolumn{3}{c}{\textbf{Compositing quality}} &
  \multicolumn{2}{c}{\textbf{Video quality}} \\
\cmidrule(lr){3-5} \cmidrule(lr){6-7}
 & &
  Lighting$\uparrow$ &
  Effects$\uparrow$ &
  Boundary$\uparrow$ &
  Temporal$\uparrow$ &
  Fidelity$\uparrow$ \\
\midrule
\multirow{2}{*}{\textit{Open-source Editing}} &
VACE~\cite{vace} &
  1.60 &
  1.11 &
  3.82 &
  \colorbox{rred}{\underline{4.96}} &
  2.90 \\
 &
MiniMax H3~\cite{minimax2026h3} &
  2.43 &
  2.97 &
  4.38 &
  4.67 &
  4.56 \\
\midrule
\multirow{3}{*}{\textit{Commercial Editing}} &
Kling v3 Omni~\cite{kling2026omni} &
  1.82 &
  2.44 &
  4.72 &
  4.89 &
  4.35 \\
 &
Runway Aleph 2.0~\cite{runwayaleph2} &
  2.56 &
  2.32 &
  4.39 &
  4.86 &
  3.23 \\
 &
Gemini Omni Flash~\cite{google2026geminiomniflash} &
  \colorbox{oorange}{2.69} &
  2.22 &
  \colorbox{oorange}{4.77} &
  4.87 &
  4.00 \\
\midrule
\multirow{3}{*}{\textit{Expert}} &
Over++~\cite{over++} &
  1.05 &
  \colorbox{oorange}{3.82} &
  4.33 &
  \colorbox{oorange}{4.92} &
  4.60 \\
 &
GenCompositor~\cite{gencompositor} &
  2.31 &
  1.93 &
  4.73 &
  4.79 &
  \colorbox{rred}{\underline{4.77}} \\
 &
\textbf{Ours} &
  \colorbox{rred}{\underline{4.14}} &
  \colorbox{rred}{\underline{4.33}} &
  \colorbox{rred}{\underline{4.93}} &
  \colorbox{rred}{\underline{4.96}} &
  \colorbox{oorange}{4.64} \\
\bottomrule
\end{tabular}
}
\end{center}
\vspace{-2mm}
\end{table*}

\subsection{Bidirectional Training Data Construction}
\label{sec:data_curation}
Paired videos capturing both directions of FG-BG interaction are scarce. To address this, we construct mutual pairs from real videos. For each video $V$, we obtain a relit counterpart $\tilde V$ and recover the clean BGs $B$ and $\tilde B$ of both. Pasting the FG of $V$ onto $\tilde B$ yields a rough composite with $\tilde V$ as the target, and vice versa, so each pair requires both FG relighting and BG effect removal. 

\noindent\textbf{FG Relighting.}
Rather than applying global photometric transforms~\cite{gencompositor,hyoutube}, we vary FG shading under eight lighting directions and ten colors. An image editor~\cite{adobe2025fireflyim5} relights the first frame of $V$, and GenProp~\cite{genprop} propagates the edit temporally, yielding $\tilde V$ with the same content and motion.

\noindent\textbf{BG Effect Removal.}
We first select effect-rich videos by calculating the ratio of effect area~\cite{objectclear} to FG area. SVOR~\cite{svor} then removes the FG and its effects to recover the clean BGs. For residual effects (\eg, mirror reflections), we employ a VLM~\cite{Qwen3-VL} to expand the removal mask to include the effect region with SAM 3~\cite{carion2026sam3} and repeat removal.

\noindent\textbf{Structured Text Captioning.}
Qwen3.8-27B~\cite{qwen38} captions each training pair from its GT video, BG video, and FG mask, describing FG-BG interaction (lighting, shadows, and reflections). During training, we randomly use either the Qwen caption or a fixed default caption, so the model works both with and without a description at inference.

\subsection{Real-world Evaluation Benchmark}
\label{subsec:evaluation}
\noindent\textbf{Benchmark Curation.}
We curate 50 plausible, out-of-distribution FG-BG combinations, covering people, animals, and objects in scenes with varied lighting conditions and reflective surfaces. These cases test whether a method can both adapt FG appearance to lighting and generate appropriate FG-induced effects on the BG. 
Since these combinations have no GT composite videos, we design a VLM-assisted evaluation pipeline for video compositing~\cite{pai}.

\noindent\textbf{Evidence-based VLM Evaluation.} 
To make GT-free VLM judgments more consistent across methods, we use a three-step protocol grounded in evidence~\cite{zeng2026videoargus,cong2026omnixref}. \textit{Step 1.} Given only the rough composite and FG mask, the VLM identifies scene cues and establishes evaluation criteria without seeing any method's output. \textit{Step 2.} It inspects each output at matched times and regions, supported by deterministic measurements where applicable. \textit{Step 3.} It assigns evidence-backed \emph{match}, \emph{partial}, or \emph{mismatch} labels, mapped to scores of 5, 2.5, and 0, along five complementary dimensions: \textbf{(1) Lighting}, assessing FG illumination consistency with scene cues; \textbf{(2) Effects}, evaluating the plausibility of FG-induced shadows and reflections on the BG; \textbf{(3) Boundary Integration}, assessing the naturalness of FG-BG transitions;  \textbf{(4) Temporal Consistency}, measuring the stability of appearance and consistency across frames; and \textbf{(5) Content Fidelity}, measuring preservation of FG identity, motion, and unaffected BG content.
The supplementary material details the evidence collection and scoring rules per dimension.

\begin{figure*}[!t]
\begin{center}
    \vspace{-1mm}
    \includegraphics[width=\linewidth]{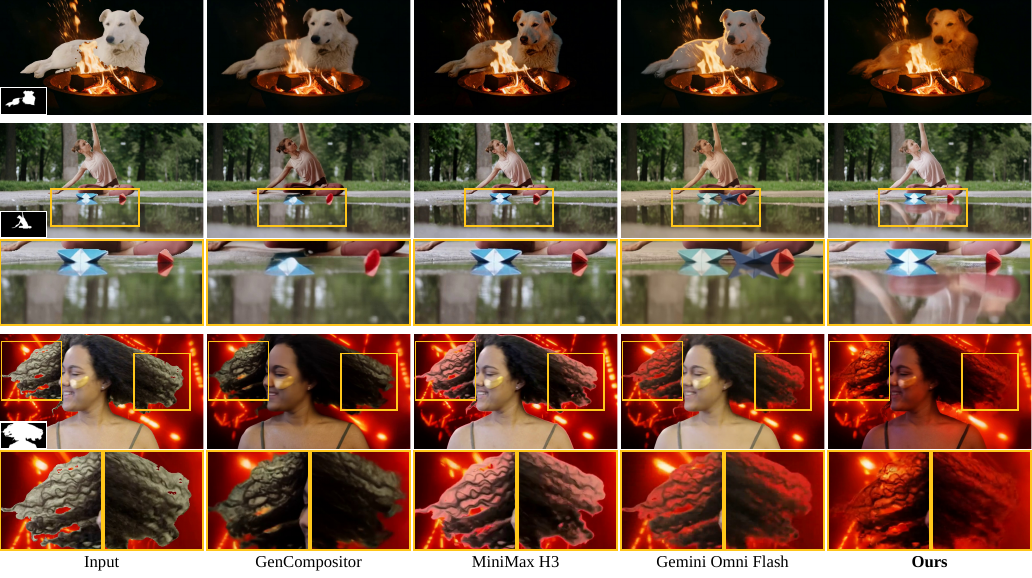}
    \vspace{-7mm}
    \caption{\textbf{Qualitative comparisons on real-world video composites from our benchmark.} Our method significantly outperforms expert compositing models (GenCompositor~\cite{gencompositor}), open-source video editing models (MiniMax H3~\cite{minimax2026h3}), and commercial video editing models (Gemini Omni Flash~\cite{google2026geminiomniflash}) in lighting, effects, boundary integration, and fidelity under challenging conditions, \eg, firelight at night (top), reflections on water (middle), and the source background pixels left between hair strands (bottom). \textbf{(Zoom-in for best view)}
    }
    \vspace{-4mm}
\label{fig:qualitative}
\end{center}
\end{figure*}

\section{Experiments}
\label{sec:exp}

\noindent\textbf{Training Datasets.}
The bidirectional training data in Sec.~\ref{sec:data_curation} are built upon three sources of videos: (1) 1,386 real videos from free footage websites, (2) 979 internally collected real videos with rich effects, and (3) 1,482 synthetic clips with occlusions between entities from 360$^\circ$-Motion~\cite{360motion}.
We also use 25,661 image pairs from internally collected object removal datasets, with each image treated as a single-frame video.

\noindent\textbf{Training Details.}
Our model is built upon Wan2.2-TI2V-5B~\cite{wan2025}, an open-source pretrained DiT model~\cite{dit}.
The VAE latent of the rough composite $V_r$ and the visibility mask $M_v$ downsampled to the latent resolution are concatenated with the noisy latent along the channel dimension, and the added input channels of the patch embedding are zero-initialized.
We fine-tune the patch embedding together with LoRA~\cite{hu2022lora} of rank 512 on 32 A100-80G GPUs with a batch size of 64.
All training samples are resized to $832\times480$, and the length of video clips is extended from 49 to 81 frames.

\begin{figure*}[!t]
\begin{center}
    \vspace{-1mm}
    \includegraphics[width=\linewidth]{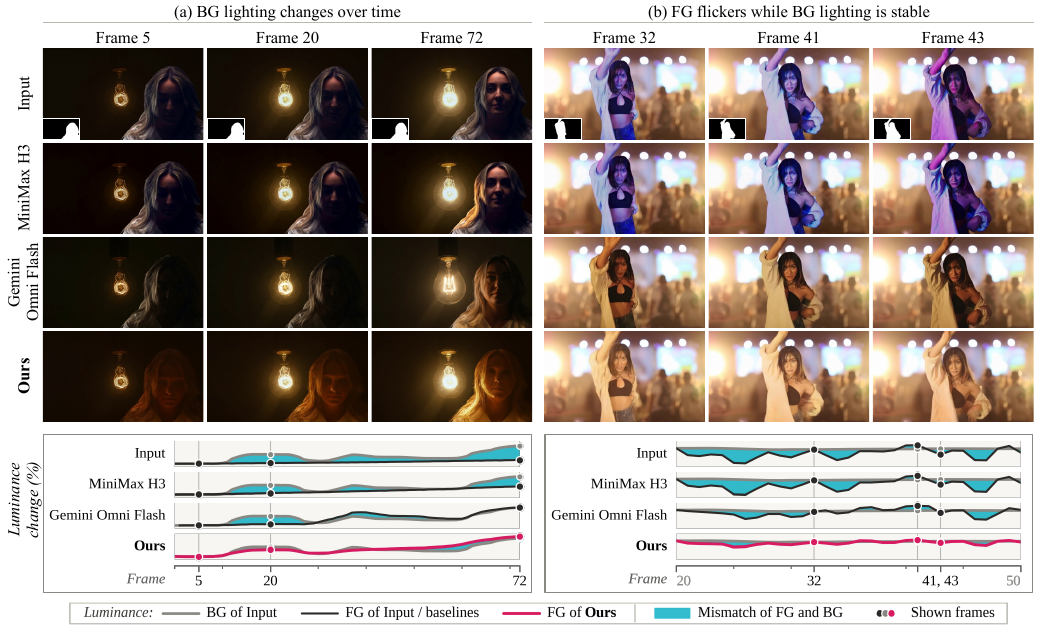}
    \vspace{-6mm}
    \caption{\textbf{Qualitative comparisons on temporal consistency in challenging cases.} 
    Our model outperforms open-source and commercial video editing models (MiniMax H3~\cite{minimax2026h3} and Gemini Omni Flash~\cite{google2026geminiomniflash}) in keeping the FG lighting consistent with the BG over time, \eg, (a) brightening the FG as the bulb gradually turns brighter and (b) removing the colored FG flickers under stable BG lighting. The plots show the relative change (\%) of the mean luminance of the FG and the input BG w.r.t. the first plotted frame.
    }
    \vspace{-3mm}
\label{fig:qualitative_temporal}
\end{center}
\end{figure*}

\subsection{Comparisons}
We compare our method with \textit{expert compositing models}: Over++~\cite{over++} and GenCompositor~\cite{gencompositor}. Since few expert models are publicly available, we also include \textit{open-source video editing models}: AnyV2V~\cite{anyv2v}, VACE~\cite{vace}, and MiniMax H3 (H3-Base-Ref2VA)~\cite{minimax2026h3}, as well as the latest \textit{commercial video editing models}: Kling v3 Omni~\cite{kling2026omni}, Runway Aleph 2.0~\cite{runwayaleph2}, and Gemini Omni Flash~\cite{google2026geminiomniflash}.

\subsubsection{Quantitative Evaluation}
\noindent\textbf{Reference-based Evaluation.}
Following~\cite{over++,flexcomposer}, we evaluate FG-to-BG effects on the 50 DAVIS videos~\cite{davis}, where SVOR~\cite{svor} removes the object and its effects to form the BG, and the original video serves as the GT. The rough composite thus differs from the GT mainly in the missing effects. As shown in Table~\ref{tab:quantitative}, our method achieves the best image-level PSNR, SSIM~\cite{ssim}, LPIPS~\cite{lpips}, and CLIP similarity~\cite{clip}, as well as video-level FVD~\cite{fvd} and VMAF~\cite{vmaf}. Unlike video editing models that alter the BG and expert models that sometimes miss shadows or reflections, ours restores the effects while preserving the content.

\noindent\textbf{Ground-truth-free Evaluation.}
We further evaluate real-world composites on our benchmark (Sec.~\ref{subsec:evaluation}) with Gemini 3.8 Flash~\cite{google2026gemini38flash} as the VLM (Table~\ref{tab:quantitative_vlm}). Although video editing models are temporally stable, even the latest commercial ones perform poorly on both FG Lighting and BG Effects, showing that a dedicated compositing model is still needed. Expert models GenCompositor~\cite{gencompositor} and Over++~\cite{over++} achieve high Fidelity but are weak in FG Lighting, while VACE~\cite{vace} alters the BG colors, leading to the lowest Fidelity. In contrast, our method achieves the best FG Lighting, BG Effect, and Boundary scores, while staying competitive in video quality with the best Temporal (tied with VACE) and the second-best Fidelity.
\begingroup
\linespread{1.08}\selectfont

\subsubsection{Qualitative Evaluation}
\noindent\textbf{Diverse Interactions.}
Fig.~\ref{fig:qualitative} shows real-world composites with diverse FG-BG interactions.
The expert model GenCompositor~\cite{gencompositor} only adjusts the pasted FG globally, leaving the dog white under firelight and the source BG pixels between the hair strands, and generates no reflection on the water. The video editing models MiniMax H3~\cite{minimax2026h3} and Gemini Omni Flash~\cite{google2026geminiomniflash} also miss the reflection and fail to blend the hair strands, while Gemini Omni Flash even alters the paper boats as it regenerates the whole video. In contrast, only our method relights the FG (top), casts a reflection consistent with those of the boats (middle), and blends the hair strands into the new BG (bottom).

\noindent\textbf{Time-Varying Scenes.}
Fig.~\ref{fig:qualitative_temporal} compares our method with video editing models in two challenging cases where the FG lighting should follow the BG over time.
When the bulb brightens (a), MiniMax H3~\cite{minimax2026h3} keeps the cool, dim input FG, and Gemini Omni Flash~\cite{google2026geminiomniflash} brightens it out of sync with the bulb. Under stable BG lighting (b), MiniMax H3 keeps the colored FG flicker, and Gemini Omni Flash still flickers in brightness. In contrast, our method brightens the FG with the bulb and removes the flicker, yielding the smallest FG-BG luminance mismatch in the plots.

\begin{table}[t!]
\vspace{0mm}
\caption{Ablation study of auxiliary loss $\mathcal{L}_{SIM}$ and the prompt. All variants are trained with $\mathcal{L}_{FM}$, and Exp.~(a) serves as the baseline. ``Default'' denotes the default text prompt, and ``Descr.'' denotes the descriptive prompt captioned by Qwen3.8-27B~\cite{qwen38}.}
\centering
\vspace{-2mm}
\renewcommand{\arraystretch}{1.1}
\renewcommand{\tabcolsep}{2mm}
\resizebox{\linewidth}{!} {
\begin{tabular}{l|cc|ccccc}
\toprule
Exp. & $\mathcal{L}_{SIM}$ & Prompt & PSNR$\uparrow$ & LPIPS$\downarrow$ & CLIP$\uparrow$ & FVD$\downarrow$ & VMAF$\uparrow$\\
\midrule
(a) &            & Default & 23.08 & 0.1713 & 0.9213 & 183.4 & 39.69 \\ \midrule
(b) & \checkmark & Default & 24.16 & 0.1481 & 0.9367 & 141.7 & 50.82 \\
(c) & \checkmark & Descr.    & {\bf 24.22} & {\bf 0.1453} & {\bf 0.9388} & {\bf 129.2} & {\bf 52.00} \\ \bottomrule
\end{tabular}
}
\label{tab:ablation}
\vspace{-4mm}
\end{table}

\subsection{Ablation Study}

\noindent\textbf{Effectiveness of Auxiliary Loss $\mathcal{L}_{SIM}$.}
To validate $\mathcal{L}_{SIM}$, we train a variant with $\mathcal{L}_{FM}$ only under the same setting (Exp.~(a)).
From Table~\ref{tab:ablation}(a) to (b), adding $\mathcal{L}_{SIM}$ improves all metrics by a large margin (\eg, reducing FVD by 22.7\%), making our method outperform all baselines in Table~\ref{tab:quantitative} on these metrics.
These results indicate that explicitly supervising where and how much $V_r$ should be changed helps the model restore the FG-to-BG effects.

\noindent\textbf{Effectiveness of Descriptive Prompt.}
We further compare the default prompt with a descriptive prompt that explicitly names the interactions during inference.
As shown in Table~\ref{tab:ablation}, the descriptive prompt (Exp.~(c)) improves all metrics over the default prompt (Exp.~(b)), indicating that describing lighting or effects explicitly further boosts model performance.
Notably, even with the default prompt, our method still outperforms all baselines in Table~\ref{tab:quantitative} on these metrics.

\begin{figure}[!t]
\begin{center}
    \vspace{0mm}
    \includegraphics[width=\linewidth]{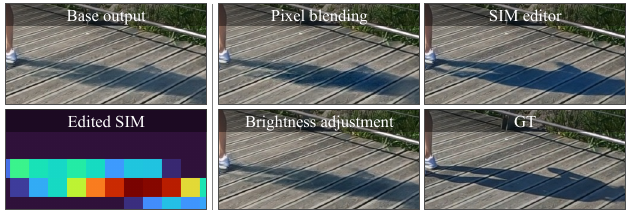}
    \vspace{-6mm}
    \caption{Comparison of strengthening the shadow with pixel blending, brightness adjustment, and our SIM editor under the same edited SIM, where the two pixel operations only darken the shadow in its original shape, while our SIM editor guides the regeneration toward a more plausible shadow closer to the GT.}
    \vspace{-9mm}
\label{fig:ablation_sim_edit}
\end{center}
\end{figure}

\noindent\textbf{Effectiveness of SIM Editor.} Under the same edited SIM, we compare our SIM editor with two training-free baselines, pixel blending and brightness adjustment, which scale the change from $V_r$ to the base output $\hat{V}_c$ and darken $\hat{V}_c$ by the SIM increase, respectively. Both only darken the shadow in its original shape, since they cannot generate new content (\cref{fig:ablation_sim_edit}). In contrast, our SIM editor edits in feature space and guides the DiT to generate a stronger shadow with a plausible shape, which is close to the GT. More evaluation and analysis are provided in the supplementary material.

\endgroup
\section{Conclusion}
\label{sec:conclusion}

We present \textit{CompSteer}, a unified framework for temporally coherent video compositing that learns and controls bidirectional FG-BG interactions via a spatiotemporal interaction map (SIM). The SIM characterizes where and how much a rough composite should change, serving as both auxiliary supervision during training and an interface for fine-grained editing. We further construct bidirectional training pairs from real videos and establish a real-world benchmark with an evidence-based, ground-truth-free evaluation protocol. Experiments show that \textit{CompSteer} outperforms both general-purpose video editing models and specialized compositing methods, while the SIM provides finer-grained control than text prompts. 
These findings highlight promising opportunities for more flexible and controllable video compositing via explicit interaction modeling.

\pagebreak
\clearpage
\setlength{\textfloatsep}{\mainOrigTextFloatSep}
\setlength{\dbltextfloatsep}{\mainOrigDblTextFloatSep}

{
    \small
    \bibliographystyle{ieeenat_fullname}
    \bibliography{main}
}

\onecolumn
\raggedbottom %
\appendix
\setcounter{figure}{0}
\setcounter{table}{0}
\renewcommand{\thefigure}{\Alph{figure}}
\renewcommand{\thetable}{\Alph{table}}
\section*{\centering Appendix}

In this supplementary material, we provide more details and results to supplement the main paper.
\cref{sec:image_video_credits} provides credits for the images and videos used in this paper.
\cref{sec:training_details} gives the training details of the DiT, the SIM predictor, and the SIM editor.
\cref{sec:data_details} details the construction of our bidirectional training data.
\cref{sec:benchmark_details} describes the curation of our real-world benchmark and how the evidence-based VLM evaluation collects evidence for each dimension.
\cref{sec:more_results} presents more results, including the performance of the SIM predictor and the SIM editor, a cross-judge validation of the VLM evaluation, and a user study showing human preferences.
We also include a demo video on our \href{https://pq-yang.github.io/projects/CompSteer/}{project page} to showcase our results on real-world cases, as well as SIM editing.
\cref{sec:limitations} discusses limitations and future work.
\cref{sec:vlm_prompts} lists the scoring rules and the prompts of the VLM evaluation for each dimension.

\renewcommand\thesection{\Alph{section}}
\setcounter{section}{0}
\addtocontents{toc}{\protect\setcounter{tocdepth}{3}}
{   
    \hypersetup{linkcolor=blue}
    \tableofcontents
}

\clearpage
\section{Image and Video Copyrights}\label{sec:image_video_credits}
The BG video in \cref{fig:framework} is from blackboxguild -- stock.adobe.com.
The BG video in the bottom example of \cref{fig:qualitative_sim_edit} is from GEMES -- stock.adobe.com.
In \cref{fig:qualitative}, the BG video of the first example is from Vahilesa -- stock.adobe.com, and that of the second example is from prostooleh -- stock.adobe.com.
Other videos in the figures are from Pexels~\cite{pexels} and Pixabay~\cite{pixabay}.
Adobe Stock~\cite{adobestock} videos are officially licensed from the website.

\section{More Training Details}
\label{sec:training_details}

\subsection{DiT}
\label{subsec:train_dit}
\noindent\textbf{Training Schedule.}
Starting from Wan2.2-TI2V-5B~\cite{wan2025}, we train the DiT in two phases, \ie, 20k steps on 49-frame clips with a learning rate of $10^{-4}$, followed by 7k steps on 81-frame clips with a learning rate of $5\times10^{-5}$.
We use AdamW with a weight decay of 0.01 and a constant learning rate without warmup.
Video and image batches alternate at every step, with 64 video clips or 128 images per batch, and each video clip is a random window of consecutive frames.

\noindent\textbf{Augmentations for Input Mask.}
At inference, the FG mask comes from video segmentation~\cite{carion2026sam3} and is often inaccurate along the boundary.
To make the model robust to such masks, we perturb the FG mask of each training sample with a probability of 0.8.
With equal chance, the mask is either dilated with a square kernel of a random odd size up to 15 pixels, which keeps a band of the source BG around the FG, or eroded with a kernel of up to 7 pixels, which cuts into the FG.
The same perturbation is applied to all frames, and both $V_r$ and $M_v$ are built from the perturbed mask, while the GT stays unchanged, so that the model learns to repair the pasted boundary from the context.

\subsection{SIM Predictor}
\label{subsec:train_predictor}
The SIM predictor reads the output of the 15th of the 30 DiT blocks, \ie, $k=15$.
For an 81-frame clip at $832\times480$, the token grid is $T_p\times H_p\times W_p=21\times15\times26$.
The GT SIM is average-pooled over the pixels and frames covered by each token, \ie, over $32\times32$ pixels in space, following the $16\times$ downsampling of the VAE and the $2\times2$ patches, and over the first frame alone or each later group of 4 frames in time, following the temporal compression of the VAE.
We set $\lambda=1$ and train the predictor jointly with the DiT during Stage 1.

\subsection{SIM Editor}
\label{subsec:train_editor}
\noindent\textbf{Architecture.}
The editor acts on the output of the same block as the SIM predictor.
Its network $f_e$ projects the normalized $\mathbf{h}$, the pair $(\hat{M}_{SIM}^{E}{\downarrow},\Delta)$, and a sinusoidal embedding of $\sigma$ to 64 channels, sums them, and applies SiLU.
A depthwise $3\times3\times3$ convolution followed by a pointwise convolution over the token grid then forms a residual branch, which yields the features $\mathbf{c}$.
The output is $f_e=\mathbf{w}+W_{out}\mathbf{c}$, where the vector $\mathbf{w}\in\mathbb{R}^{D}$ and the output layer $W_{out}$ are zero-initialized, so that the editor starts as the identity mapping.

\begin{figure}[H]
\centering
\vspace{-2mm}
\includegraphics[width=\linewidth]{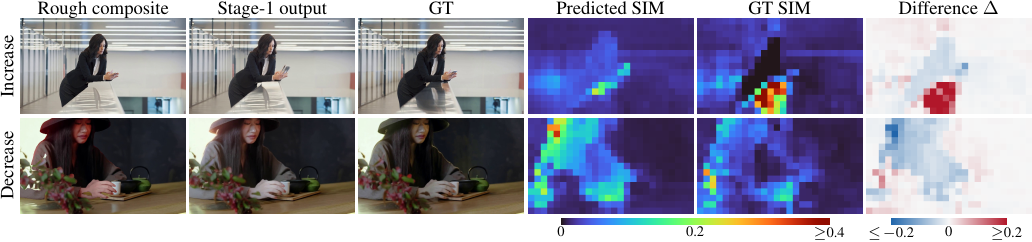}
\vspace{-4mm}
\caption{
    Training samples of the SIM editor, where the GT SIM serves as the edited SIM and the SIM predicted by the frozen model serves as the current SIM.
    Their difference $\Delta$ is positive (red) where the model underestimates the interaction and negative (blue) where it overestimates it.
    Top: the Stage-1 output misses the reflection of the woman on the glossy table, which gives $\Delta>0$ on the table.
    Bottom: the output brightens the woman, whereas the GT changes her much less, which gives $\Delta<0$ on the FG.
    }
\label{fig:editor_data}
\end{figure}

\noindent\textbf{Training Data.}
As described in Sec.~3.2 of the main paper, the training pairs of the editor are derived from the training data and model of Stage 1, without synthesizing any edited video as GT.
Specifically, we use all training pairs of the DiT, each with $V_r$, $M_v$, the caption, and $V_{gt}$.
The edited SIM is the GT SIM $M_{SIM}{\downarrow}$ over the whole token grid, while the current SIM is predicted online rather than stored.
At each step, the frozen DiT takes the GT latent noised to a sampled level $\sigma$, and the frozen SIM predictor reads $\hat{M}_{SIM}{\downarrow}$ from $\mathbf{h}$ before the editor updates it, which gives $\Delta=M_{SIM}{\downarrow}-\hat{M}_{SIM}{\downarrow}$.
Since the frozen model deviates from the GT in both directions, $\Delta$ is positive where the GT interaction is stronger than the predicted one and negative where it is weaker.
As shown in \cref{fig:editor_data}, a reflection that the model misses gives $\Delta>0$ on the receiving surface, while an over-brightened FG gives $\Delta<0$.
Both signs can also occur in different regions of the same sample, so that the editor learns to increase and decrease interactions with a single objective.

\section{Bidirectional Training Data Construction}
\label{sec:data_details}

\begin{figure}[H]
\centering
\vspace{-0mm}
\includegraphics[width=\linewidth]{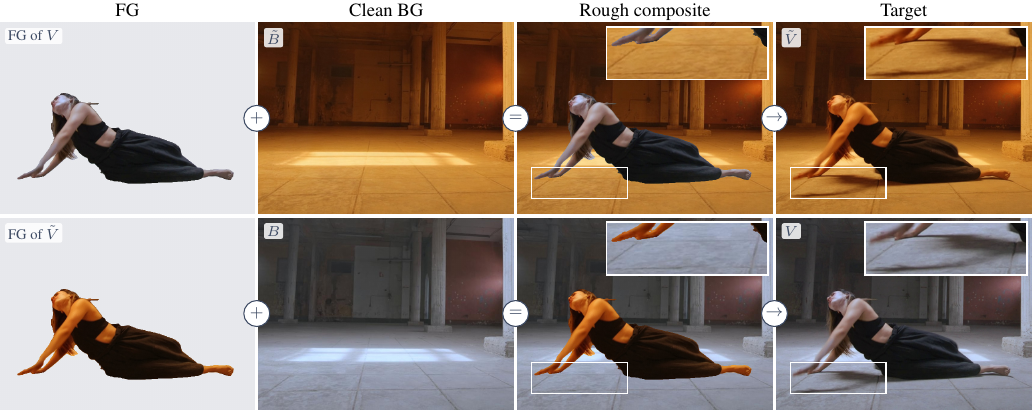}
\vspace{-2mm}
\caption{
    Mutual pairs from a real video $V$ and its relit counterpart $\tilde{V}$.
    Top: pasting the FG of $V$ onto the clean BG $\tilde{B}$ of $\tilde{V}$ gives a rough composite with $\tilde{V}$ as the target.
    Bottom: pasting the FG of $\tilde{V}$ onto the clean BG $B$ of $V$ gives a rough composite with $V$ as the target.
    In both pairs, the model has to relight the FG and restore its shadow on the floor, which the clean BGs no longer contain.
    }
\label{fig:mutual_pairs}
\vspace{-0mm}
\end{figure}

We provide more details on the training data construction in Sec.~4.1 of the main paper. \cref{fig:mutual_pairs} shows the two pairs built from a real video $V$ and its relit counterpart $\tilde{V}$.
Since the relighting keeps the content and motion, we paste the FG of each video onto the clean BG of the other with the same FG mask.
In each rough composite, the pasted FG keeps the lighting of its source video and casts no shadow or reflection.
Each pair thus supervises both directions of the FG-BG interaction, \ie, relighting the FG and restoring its effects on the BG.

\begin{figure}[H]
\centering
\includegraphics[width=\linewidth]{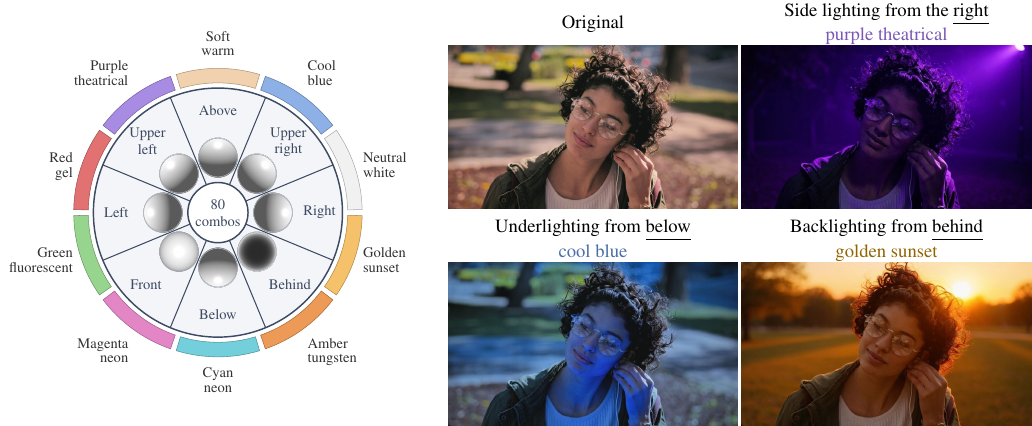}
\vspace{-2mm}
\caption{
    FG relighting by our pipeline.
    Left: the prompt combines one of 8 lighting directions (inner ring) and one of 10 colors (outer ring), \ie, 80 combinations.
    Right: the first frame of a real video relit by the image editor, where each header gives the prompt with its direction underlined and its color in the color of the wheel.
    }
\label{fig:fg_relight}
\end{figure}

\noindent\textbf{FG Relighting.}
To obtain the relit counterpart $\tilde{V}$ from a real video $V$, we employ an image editing model~\cite{adobe2025fireflyim5} to relight its first frame with a prompt that combines a lighting direction and a color, sampled at random from the 8 directions and 10 colors in \cref{fig:fg_relight} (left), \ie, 80 combinations.
GenProp~\cite{genprop} then propagates the relit frame over the rest of the frames.
As shown in \cref{fig:fg_relight} (right), the relighting changes the FG shading with the light direction, which global photometric transforms cannot produce, and relights the BG together with the FG.

\noindent\textbf{Structured Text Captioning.}
Qwen3.8-27B~\cite{qwen38} takes a few frames of the GT video and the BG video, together with the FG mask, and returns an annotation in a fixed JSON schema via guided decoding.
The annotation lists each FG-BG interaction with its type (lighting, shadow, or reflection), subject and receiver, region and extent, intensity, and type-specific attributes such as the color and direction of the light, the softness of a shadow, and the reflecting surface.
A fixed template then renders the annotation into a caption that starts with ``Harmonize the foreground with the background.'', continues with one clause per interaction in a fixed order, and ends with what to preserve, so that all captions share the same vocabulary and clause order.
During training, we randomly use either the structured caption or a fixed default caption, so that the model works both with and without a description at inference.
The default caption keeps only the opening and closing sentences, ``Harmonize the foreground with the background. Preserve the foreground's identity and motion, and the scene layout and camera motion.'', and describes no specific interaction.

\section{Real-world Evaluation Benchmark}
\label{sec:benchmark_details}
\subsection{Benchmark Curation}
\label{subsec:benchmark}
\begin{figure}[H]
\centering
\includegraphics[width=\linewidth]{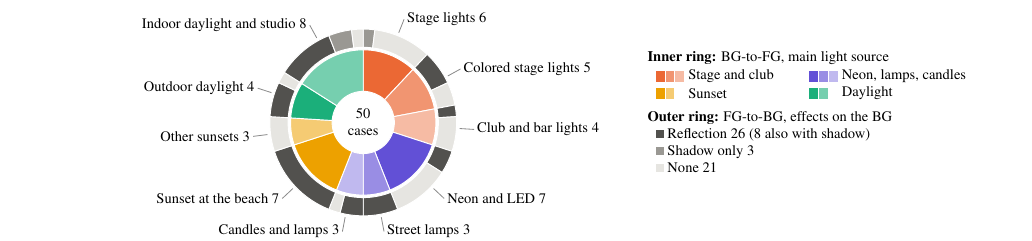}
\caption{
    Interactions covered by our benchmark (50 cases).
    The inner ring shows the main light source of the BG for BG-to-FG lighting, grouped into stage and club lights, neon signs, lamps, and candles, sunsets, and daylight.
    The lighting changes over time in 9 cases, \eg, flashing club lights, flickering neon signs, and a lamp turning from yellow to red.
    The outer ring shows the FG-to-BG effects required on the BG, \eg, reflections on wet streets, seashores, glossy floors, tabletops, and glass.
    }
\label{fig:benchmark_stats}
\end{figure}

Our benchmark contains 50 FG-BG combinations, where each FG video is pasted into a BG video from a different source at a plausible position and scale, without any color adjustment.
Each rough composite thus keeps the lighting of its FG source and lacks the effects that the FG should cast on the BG.
The FGs include people (38 cases), animals (8 cases), and transparent objects (4 cases).
As shown in \cref{fig:benchmark_stats}, the cases cover both directions of interaction, \ie, BG-to-FG lighting from stage and club lights, neon signs, lamps, candles, daylight, and sunsets, which changes over time in some cases, and FG-to-BG effects of reflections and shadows.
All videos have 81 frames at a resolution of 832$\times$480.

\subsection{Evidence-based VLM Evaluation}
\label{subsec:vlm_eval}
\begin{figure}[H]
\centering
\vspace{-3mm}
\includegraphics[width=\linewidth]{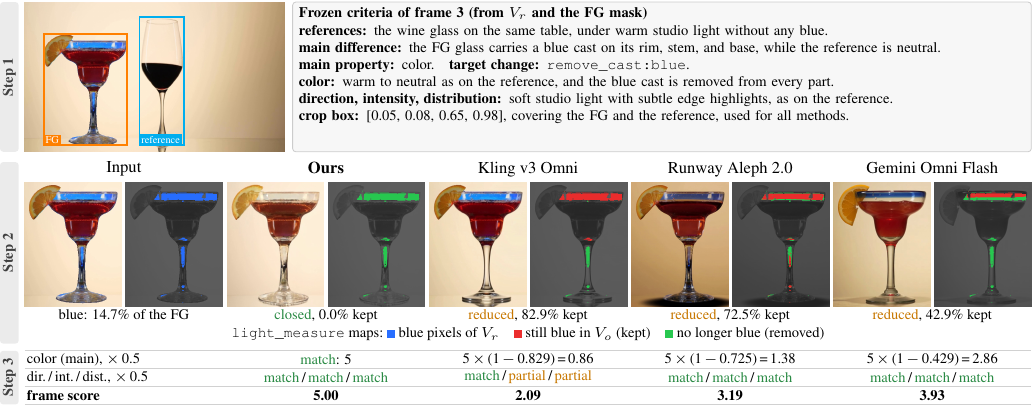}
\vspace{-6mm}
\caption{
    Lighting evaluation of a cocktail glass next to a wine glass.
    In Step~1, the VLM takes the wine glass as the reference and sets removing the blue cast of the FG glass as the target change.
    In Step~2, \texttt{light\_measure} measures the share of the blue FG pixels of $V_r$ that stay blue in each output, which shows how much of the rim stays blue after the video editing models clear the stem.
    In Step~3, this share grades the main property, \eg, $5\times(1-0.429)=2.86$, which is averaged with the mean of the other three properties.
    }
\label{fig:vlm_lighting}
\vspace{-4mm}
\end{figure}

\begin{figure}[H]
\vspace{-2mm}
\centering
\includegraphics[width=\linewidth]{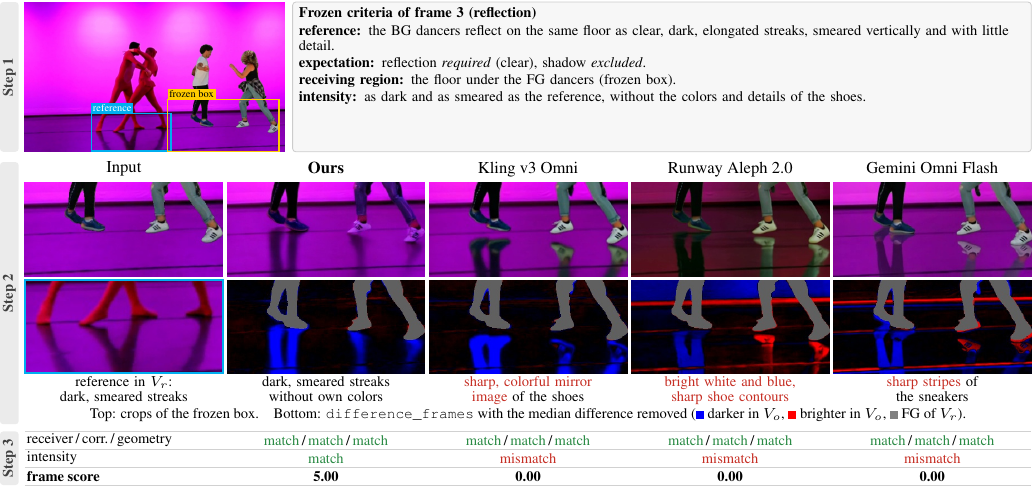}
\vspace{-6mm}
\caption{
    Effects evaluation of two dancers composited onto a stage.
    In Step~1, the BG dancers set the expected look of the required reflection, \ie, dark and smeared streaks with little detail.
    In Step~2, the crops show the look of what each output adds, while \texttt{difference\_frames} shows that all outputs darken the floor under the feet.
    In Step~3, the crisp mirror images of three video editing models show the colors and details of the shoes that the references lack, and are thus an intensity mismatch.
    }
\label{fig:vlm_effects}
\vspace{-3mm}
\end{figure}

\begin{figure}[H]
\centering
\vspace{-0mm}
\includegraphics[width=\linewidth]{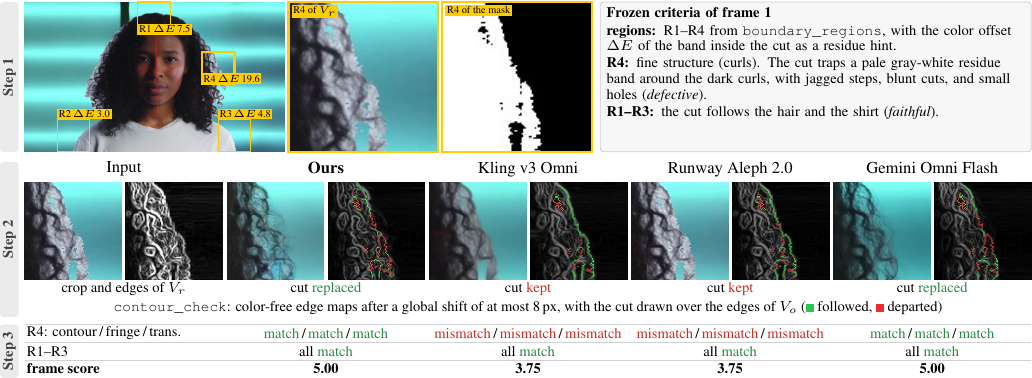}
\vspace{-6mm}
\caption{
    Boundary Integration evaluation of a woman with curly hair.
    In Step~1, the large color offset $\Delta E$ of R4 points to the pale residue that the cut traps around the curls.
    In Step~2, \texttt{contour\_check} keeps the defective cut visible after Kling v3 Omni blurs it and Runway Aleph 2.0 recolors it, while our method and Gemini Omni Flash replace it with strands over the new BG.
    In Step~3, the kept cut lowers all three properties of R4, and the frame score averages the four regions, \ie, $(5+5+5+0)/4=3.75$.
    }
\label{fig:vlm_boundary}
\vspace{-0mm}
\end{figure}

\begin{figure}[H]
\centering
\vspace{-2mm}
\includegraphics[width=\linewidth]{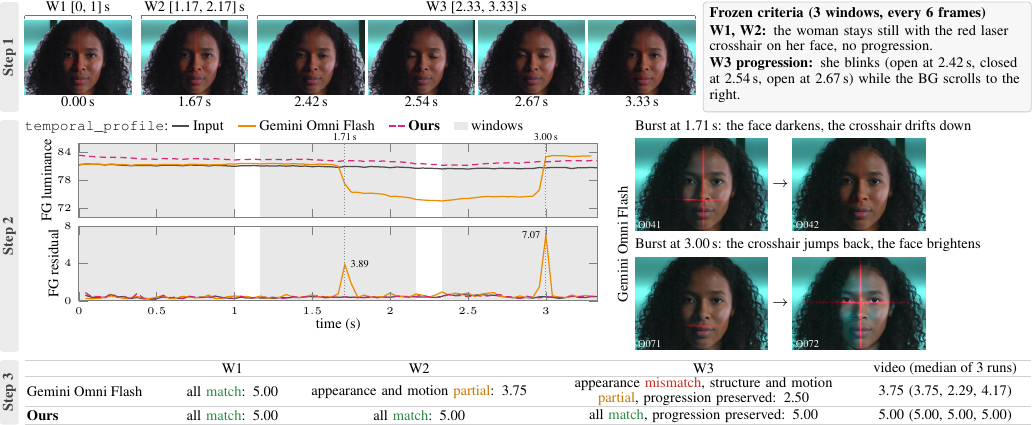}
\vspace{-6mm}
\caption{
    Temporal Consistency evaluation of the video in \cref{fig:vlm_boundary}.
    In Step~1, the VLM finds no progression in the first two windows and a blink in the third one.
    In Step~2, \texttt{temporal\_profile} shows that the FG of Gemini Omni Flash darkens at 1.71\,s and brightens at 3.00\,s while that of $V_r$ stays constant, and the bursts confirm the changes of the face and the laser crosshair.
    In Step 3, these changes lower appearance and motion in the second window, and appearance, structure, and motion in the third one, while the blink is preserved.
    }
\label{fig:vlm_temporal}
\vspace{-2mm}
\end{figure}

\begin{figure}[H]
\centering
\includegraphics[width=\linewidth]{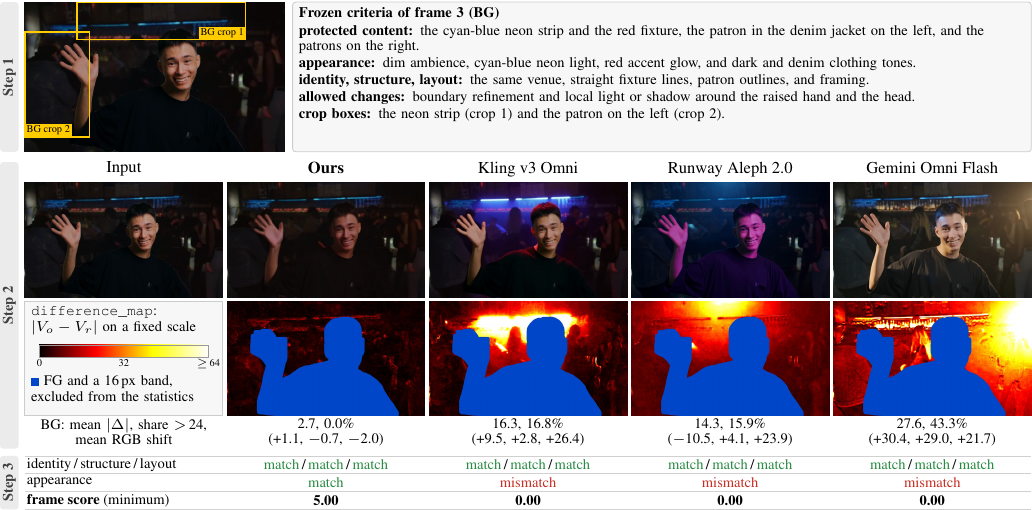}
\caption{
    Content Fidelity evaluation of a man waving in a club.
    In Step~1, the VLM lists the BG content to protect and allows only local light and shadow around the FG.
    In Step~2, \texttt{difference\_map} and its statistics show that our method leaves the BG almost unchanged, while the video editing models regrade the whole BG, \eg, with a bloom on the neon strip or a new light source.
    In Step~3, each frame takes the lowest label, so the changed appearance alone makes the frame score 0.
    }
\label{fig:vlm_fidelity}
\end{figure}

\noindent\textbf{Overview.}
We detail the evidence-based VLM evaluation in Sec.~4.2 of the main paper, which scores the five dimensions in Tab.~2 of the main paper without GT composites.
The requirements of each case are fixed from the input before any output is seen (Step~1), evidence is collected from each output at the same times and regions with deterministic tools (Step~2), and the VLM only assigns labels with cited evidence, which fixed rules turn into scores (Step~3), in line with recent evidence-grounded evaluation~\cite{zeng2026videoargus}.
\cref{fig:vlm_lighting,fig:vlm_effects,fig:vlm_boundary,fig:vlm_temporal,fig:vlm_fidelity} show how the evidence of each dimension is obtained with one example each, and more details are given in \cref{sec:vlm_prompts}.

\noindent\textbf{(1) Lighting.}
The VLM first looks for BG references, \ie, BG objects or people in the same lighting environment as the FG.
If references exist, lighting is judged against them, so the FG should be lit like them rather than as strongly as possible.
Otherwise, the criteria for the direction, color, intensity, and distribution of the light come from BG cues such as light sources.
Below, we take a case with references as an example (\cref{fig:vlm_lighting}).
In Step~1, the VLM describes how the references are lit apart from their own colors, and records the main difference between the FG and the references together with a measurable target change, \ie, darker, brighter, adding a cast of a hue, or removing a cast of a hue.
In Step~2, \texttt{light\_measure} compares the FG of $V_o$ with that of $V_r$ in CIELAB, \ie, the exposure of its lit parts, the cast of its near-neutral parts, and the kept share of each hue family.
It checks the trend of the main difference read by the VLM, \eg, a lightness change of less than 5 in the required direction counts as unchanged, and for a removed cast, the kept share also grades the main property.

\clearpage
\noindent\textbf{(2) Effects.}
Shadows and reflections are judged separately, and their expected look is set by the BG rather than by the pasted FG.
For each effect, the VLM first looks for BG references, \ie, BG objects on or near the surfaces that receive the FG's shadow or reflection.
If references exist, their effects decide whether the FG should produce a visible effect and how it should look.
Otherwise, the expectation comes from the illumination cues and the material of the receiving surface.
Below, we take a case with references as an example (\cref{fig:vlm_effects}).
In Step~1, the VLM describes the effects of the references by darkness, color, detail, sharpness, length, and direction, labels each frame as \emph{required} (clear or faint), \emph{optional}, or \emph{excluded}, and freezes a box on the receiving region.
In Step~2, crops of the box show the look of the output, including its details, for the VLM to compare with the references.
In addition, \texttt{difference\_frames} shows where $V_o$ is darker or brighter than $V_r$ in the box after removing their median difference, which locates what the output adds.

\noindent\textbf{(3) Boundary Integration.}
Boundary Integration checks whether the output repairs the defects of the rough cut rather than only recoloring them (\cref{fig:vlm_boundary}).
In Step~1, \texttt{boundary\_regions} places up to four square regions along the mask boundary by farthest point sampling and reports the color offset of the band inside the cut as a residue hint.
In each region, the VLM records the edge type and the defects of the cut, \ie, residue of the source BG, blunt cuts through fine structure, stair steps, holes, and slivers.
In Step~2, \texttt{contour\_check} aligns $V_o$ to $V_r$ by a global shift of at most 8\,px and draws the cut over the color-free edges of $V_o$, so a defect stays visible even if it is recolored, darkened, or blurred, and the VLM decides whether it is kept, partly kept, or replaced.

\noindent\textbf{(4) Temporal Consistency.}
Temporal Consistency is judged against the events of $V_r$ at the same times, so a frozen or delayed output cannot score high only by being stable (\cref{fig:vlm_temporal}).
In Step~1, \texttt{temporal\_profile} measures per-frame curves of the FG and BG luminance, the optical-flow magnitude~\cite{farneback2003two}, and the residual after motion compensation in the FG, the BG, and a band along the boundary, which captures changes that motion cannot explain, \eg, flicker.
With these curves and the frames of each window sampled every 6 frames, the VLM times the events in $V_r$ and writes a progression requirement for each window.
In Step~2, the curves of $V_o$ are overlaid on those of $V_r$ with the times when they deviate and the lag of $V_o$, estimated by dynamic time warping~\cite{sakoe1978dynamic} within $\pm 8$ frames, and the VLM verifies each deviation with a burst of consecutive frames, where a deviation driven by an event in $V_r$ is not a defect.

\noindent\textbf{(5) Content Fidelity.}
Content Fidelity separates the changes that a composite should make from those it should not, with the FG and the BG judged separately.
Below, we take the BG as an example (\cref{fig:vlm_fidelity}).
In Step~1, the VLM records checkable facts of the BG, \eg, its tone and the states of light sources, and lists the allowed changes, \ie, local shadows, reflections, and light caused by the FG.
For the FG, the facts include its intrinsic colors, and the allowed changes are relighting and boundary refinement.
In Step~2, the VLM first decides whether the BG is present, missing, or replaced.
Then \texttt{difference\_map} shows $|V_o-V_r|$ on a fixed scale with the FG masked out, together with statistics of the BG, and the VLM has to explain every compact hot region as decoding noise, an allowed effect, or a change of the BG.

\section{More Results}
\label{sec:more_results}
\subsection{SIM Predictor Performance}
\label{subsec:sim_predictor}
\noindent\textbf{Overview.}
The predicted SIM serves as our editing interface (Sec.~3.2 of the main paper), so it should reflect where and how much the model actually changes the rough composite.
We assess two properties of the predicted SIM: (1) \textit{consistency} with the change made by the model, and (2) \textit{accuracy} against the GT SIM on the 50 DAVIS videos~\cite{davis} (Tab.~1 of the main paper).

\begin{table}[H]
\begin{center}
\caption{
    Performance of the SIM predictor.
    Left: Pearson's $r$ with the actual change of our model, where FG and BG are the regions mostly covered and not covered by the FG mask.
        Right: accuracy against the GT SIM in the BG of DAVIS, where AUROC is the area under the ROC curve for detecting the effect regions (GT SIM $>0.05$), and the actual change of our model serves as a reference.
    The distance prior (gray) predicts the SIM of each BG token only from its distance to the FG, as the average GT SIM at the same distance in the other videos.
    }
\label{tab:sim_pred}
\vspace{-2mm}
\renewcommand{\arraystretch}{1.3}
\setlength{\tabcolsep}{6pt}
\setlength{\aboverulesep}{0pt}
\setlength{\belowrulesep}{0pt}
\begin{tabular}{*{3}{>{\centering\arraybackslash}p{70.7pt}} | *{3}{>{\centering\arraybackslash}p{70.7pt}}}
\toprule
\multicolumn{3}{c|}{\textbf{Consistency with model output} (Pearson $r$ $\uparrow$)} &
  \multicolumn{3}{c}{\textbf{Accuracy against GT SIM} (DAVIS, BG)} \\
\cmidrule(lr){1-3} \cmidrule(lr){4-6}
Tested Region & Our benchmark & DAVIS~\cite{davis} & & Pearson $r$ $\uparrow$ & AUROC $\uparrow$ \\
\midrule
All & 0.988 & 0.956 & \textcolor{gray}{Distance prior} & \textcolor{gray}{0.225} & \textcolor{gray}{0.650} \\
FG & 0.966 & 0.882 & Predicted SIM & 0.809 & 0.932 \\
BG & 0.932 & 0.927 & \textit{Actual change} & 0.818 & 0.921 \\
\bottomrule
\end{tabular}
\end{center}
\vspace{-4mm}
\end{table}

\begin{figure}[H]
\begin{center}
    \includegraphics[width=\linewidth]{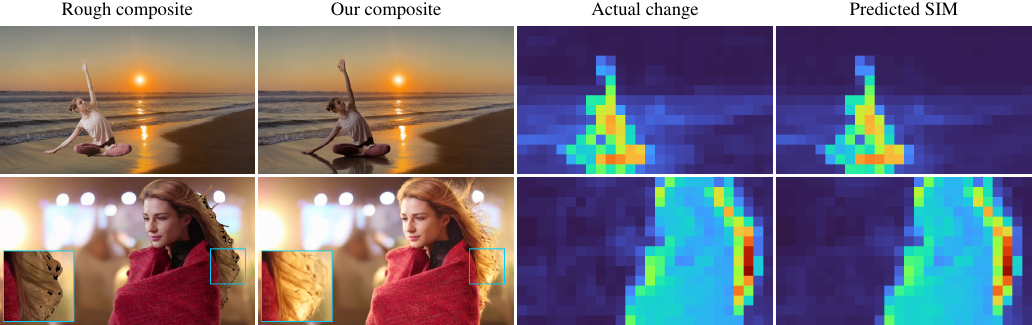}
    \vspace{-4mm}
    \caption{\textbf{Predicted SIMs on our benchmark.} Top: the predicted SIM identifies the regions of the FG lighting and the reflection, while the rest of the BG stays unchanged. Bottom: it captures the stronger changes on the left side close to the light source and on the hair that needs blending, where pixels of the source video remain (zoomed in). All SIMs share the same color scale.
    }
\label{fig:sim_pred_benchmark}
\end{center}
\vspace{-4mm}
\end{figure}

\noindent\textbf{Consistency with Model Output.}
The predicted SIM closely matches the change made by our model.
We compare it with the actual change of the model, pooled in the same way as the GT SIM (Sec.~3.1 of the main paper).
As shown in \cref{tab:sim_pred} (left), its correlation with the actual change is close to 1 on both our benchmark and DAVIS~\cite{davis}, and stays high within the FG and in the BG, showing that it captures how the change varies rather than only separating the FG from the BG.
In \cref{fig:sim_pred_benchmark}, it accurately identifies the regions of the FG lighting and the reflection while the rest of the BG stays unchanged (top), and captures the stronger changes on the side close to the light source and on the hair that needs blending (bottom).

\begin{figure}[H]
\begin{center}
    \includegraphics[width=\linewidth]{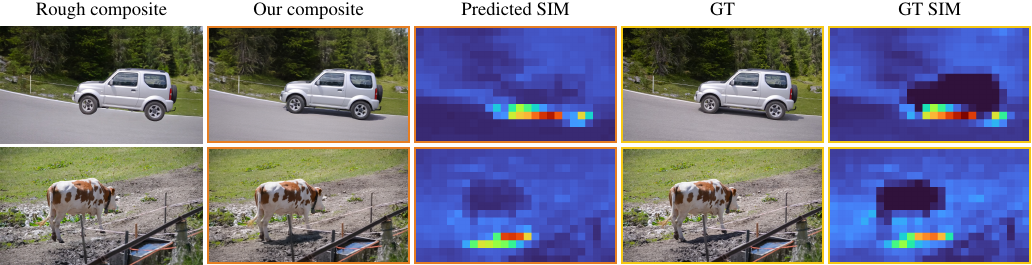}
    \vspace{-6mm}
        \caption{\textbf{Predicted SIMs on DAVIS.} The rough composite takes the car and the cow from the GT video but misses their shadows, so the GT SIM highlights these shadows and is zero on the FG. The predicted SIM highlights the same shadows, while other BG regions stay low. Orange frames pair our composite with the predicted SIM, and yellow frames pair the GT with the GT SIM. All SIMs share the same color scale.
    }
\label{fig:sim_pred_davis}
\end{center}
\vspace{-4mm}
\end{figure}

\noindent\textbf{Accuracy against GT SIM.}
On DAVIS~\cite{davis}, the predicted SIM also locates the GT effects in the BG, with an accuracy close to that of the actual change of our model.
Here, the target is the GT SIM $M_{SIM}{\downarrow}=|V_{gt}-V_r|{\downarrow}$, which is nonzero only in the BG since the FG is taken from the original video, so we evaluate it on the BG tokens.
Since the effects usually lie close to the FG, a SIM that only highlights the area around the FG could also score well.
We thus compare the predicted SIM with a distance prior, which predicts each BG token only from its distance to the FG.
As shown in \cref{tab:sim_pred} (right), it far outperforms this prior, showing that it locates the effects themselves rather than the area around the object.
In the two examples of \cref{fig:sim_pred_davis}, the car and the cow cast shadows on the ground.
The predicted SIM highlights these shadows, closely matching the GT SIM in location, shape, and intensity, while other BG regions stay low.

\subsection{SIM Editor Performance}
\label{subsec:sim_editor}
\noindent\textbf{Overview.}
The SIM editor writes the user-edited SIM back into the DiT (Sec.~3.2 of the main paper), so the edited composite should follow the edited SIM in where and how much it changes, without introducing artifacts.
Beyond the qualitative comparison in Fig.~7 of the main paper, we evaluate it in two scenarios: (1) \textit{effect editing} on the 50 DAVIS videos~\cite{davis}, where the GT is available, and (2) \textit{lighting editing} on our benchmark, where the GT is not available.

\begin{figure}[H]
\begin{center}
    \includegraphics[width=\linewidth]{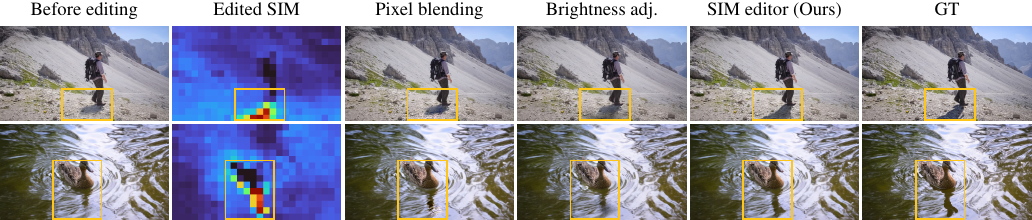}
    \vspace{-6mm}
    \caption{\textbf{Effect editing on DAVIS.} Given the GT SIM as the edited SIM, our SIM editor strengthens the shadow (top) and the reflection (bottom) with shapes close to the GT. In contrast, pixel blending amplifies the noise, and brightness adjustment only darkens the edited regions without forming the shapes of the effects. Yellow boxes mark the effect regions.
    }
\label{fig:sim_edit_effect}
\end{center}
\vspace{-4mm}
\end{figure}

\noindent\textbf{Effect Editing.}
Given the same edited SIM, our SIM editor follows the edit more faithfully and recovers the GT effects better than the training-free baselines.
On DAVIS, we set the edited SIM to the GT SIM and compare with pixel blending and brightness adjustment, which receive the same edited SIM.
We measure the response to the edit, \ie, Pearson's $r$ between the requested change (the edited SIM minus the predicted SIM) and the actual change of the composite on the BG tokens.
As shown in \cref{tab:sim_edit_effect}, our SIM editor achieves a much higher correlation.
In \cref{fig:sim_edit_effect}, our SIM editor generates the shadow and the reflection with shapes close to the GT, while the baselines produce noisy artifacts or coarse darkening.

\begin{table}[H]
\begin{center}
\caption{
    Effect editing on DAVIS.
    All methods start from our composite and receive the GT SIM as the edited SIM.
    We report the response to the edit, \ie, Pearson's $r$ between the requested change and the actual change on the BG tokens, averaged over the 50 videos.
    }
\label{tab:sim_edit_effect}
\vspace{-3mm}
\renewcommand{\arraystretch}{1.3}
\setlength{\tabcolsep}{6pt}
\setlength{\aboverulesep}{0pt}
\setlength{\belowrulesep}{0pt}
\begin{tabular}{>{\centering\arraybackslash}p{148.4pt} | *{3}{>{\centering\arraybackslash}p{100pt}}}
\toprule
Method & Pixel blending & Brightness adjustment & SIM editor (Ours) \\
\midrule
Response to edit (Pearson $r$ $\uparrow$) & 0.659 & 0.643 & \textbf{0.829} \\
\bottomrule
\end{tabular}
\end{center}
\vspace{-4mm}
\end{table}

\begin{figure}[H]
\begin{center}
    \includegraphics[width=\linewidth]{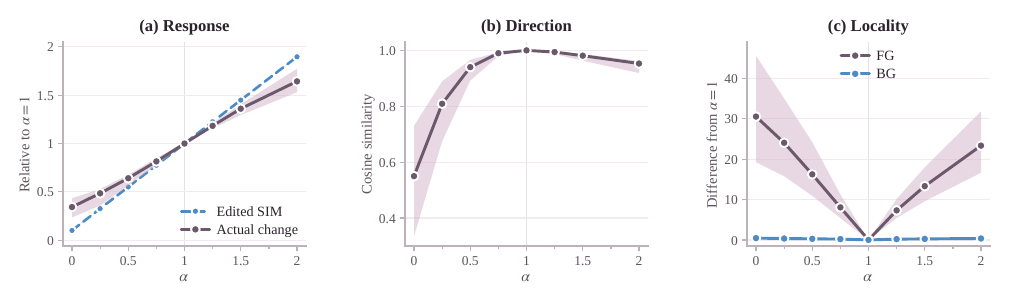}
    \vspace{-6mm}
            \caption{\textbf{Response to lighting editing on our benchmark.} The predicted SIM in the FG is multiplied by $\alpha$, where $\alpha=1$ (vertical line) is the unedited composite. Lines and shaded areas are medians and interquartile ranges over the 50 cases. 
            (a) The actual change of the FG follows the edited SIM and increases with $\alpha$. 
            (b) The edit keeps the color and direction of the FG lighting, as the FG change has a cosine similarity close to 1 with that at $\alpha=1$, except near $\alpha=0$, where the FG lighting is almost removed.
            (c) The edit changes the FG more as $\alpha$ moves away from 1, while the BG stays almost unchanged.
    }
\label{fig:sim_edit_response}
\end{center}
\vspace{-4mm}
\end{figure}

\begin{figure}[H]
\begin{center}
    \includegraphics[width=\linewidth]{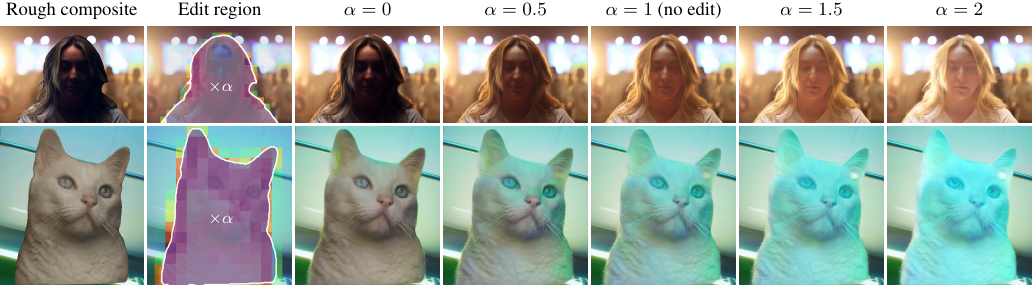}
    \vspace{-6mm}
    \caption{\textbf{Lighting editing on our benchmark.} The edit region (purple), \ie, the FG, is painted on the predicted SIM overlaid on our composite. Multiplying the SIM by $\alpha$ in this region gradually weakens ($\alpha<1$) or strengthens ($\alpha>1$) the warm stage light (top) and the cyan ambient light (bottom), while preserving the color and direction of the lighting and keeping the BG unchanged. $\alpha=1$ is our composite without editing.
    }
\label{fig:sim_edit_lighting}
\end{center}
\vspace{-4mm}
\end{figure}

\noindent\textbf{Lighting Editing.}
Multiplying the predicted SIM in the FG continuously weakens or strengthens the FG lighting, while the BG stays unchanged.
On the 50 cases of our benchmark, we multiply the predicted SIM in the FG by $\alpha$ from 0 to 2, and measure how the composite changes relative to the unedited one ($\alpha=1$).
As shown in \cref{fig:sim_edit_response}, the actual change of the FG follows the edited SIM and strictly increases with $\alpha$ (a), keeps the color and direction of the FG lighting except near $\alpha=0$ (b), and leaves the BG almost unchanged (c).
In \cref{fig:sim_edit_lighting}, the warm stage light and the cyan ambient light are gradually weakened or strengthened, with their colors and directions preserved.

\subsection{Cross-Judge Validation of VLM Evaluation}
\label{subsec:cross_judge}
\noindent\textbf{Overview.}
The ground-truth-free evaluation in Tab.~2 of the main paper relies on a single VLM judge, Gemini 3.8 Flash~\cite{google2026gemini38flash}.
A single judge may have its own preferences, and this judge also comes from the same provider as one of the compared video editing models, Gemini Omni Flash~\cite{google2026geminiomniflash}.
To examine whether our conclusions depend on the judge, we re-run the entire evaluation with \textbf{GPT-6.1 Sol}~\cite{openai2026gpt61sol}, a VLM from OpenAI.
It is involved in neither any compared method nor our data construction, which uses Qwen3-VL~\cite{Qwen3-VL} and Qwen3.8-27B~\cite{qwen38} (Sec.~4.1 of the main paper).
In the following, we refer to the two VLMs as the \textbf{Gemini judge} and the \textbf{GPT judge}.

\noindent\textbf{Setup.}
The GPT judge follows the three-step protocol in Sec.~4.2 of the main paper with the same prompts, tools, and mapping from labels to scores.
It runs all three steps by itself, including Step~1, so its evaluation criteria are derived independently of the Gemini judge.
We measure the agreement between the two judges at two levels: (1) Spearman's $\rho$ between the mean scores of the 8 methods, and (2) the pairwise agreement, \ie, the percentage of method pairs within a case that both judges order in the same way, excluding the pairs tied under either judge.

\begin{table}[!htbp] %
\begin{center}
\caption{
    Quantitative comparisons on our real-world benchmark with two VLM judges, Gemini 3.8 Flash~\cite{google2026gemini38flash} and GPT-6.1 Sol~\cite{openai2026gpt61sol}, and the agreement between them.
    For each judge, the best and second-best results are marked in \colorbox{rred}{\underline{red}} and \colorbox{oorange}{orange}, respectively.
    Bottom (blue): Spearman's $\rho$ between the mean scores of the 8 methods under the two judges, and the pairwise agreement, \ie, the percentage of method pairs within a case that both judges order in the same way, excluding the pairs tied under either judge.
    }
\label{tab:cross_judge_scores}
\vspace{-1mm}
\renewcommand{\arraystretch}{1.3}
\setlength{\tabcolsep}{6pt}
\setlength{\aboverulesep}{0pt}
\setlength{\belowrulesep}{0pt}
\setlength{\fboxsep}{2pt}
\begin{tabular}{>{\raggedright\arraybackslash}p{88pt} >{\raggedright\arraybackslash}p{96pt} | *{3}{>{\centering\arraybackslash}p{45.4pt}} | *{2}{>{\centering\arraybackslash}p{45.4pt}}}
\toprule
\multirow{2}{*}{\textbf{Type}} &
\multirow{2}{*}{\textbf{Method}} &
  \multicolumn{3}{c|}{\textbf{Compositing quality}} &
  \multicolumn{2}{c}{\textbf{Video quality}} \\
\cmidrule(lr){3-5} \cmidrule(lr){6-7}
 & &
  Lighting$\uparrow$ &
  Effects$\uparrow$ &
  Boundary$\uparrow$ &
  Temporal$\uparrow$ &
  Fidelity$\uparrow$ \\
\midrule
\rowcolor{gray!12} \multicolumn{7}{c}{\textit{Judge: Gemini 3.8 Flash}} \\
\midrule
\multirow{2}{*}{\textit{Open-source Editing}} & VACE~\cite{vace} & 1.60 & 1.11 & 3.82 & \colorbox{rred}{\underline{4.96}} & 2.90 \\
 & MiniMax H3~\cite{minimax2026h3} & 2.43 & 2.97 & 4.38 & 4.67 & 4.56 \\
\midrule
\multirow{3}{*}{\textit{Commercial Editing}} & Kling v3 Omni~\cite{kling2026omni} & 1.82 & 2.44 & 4.72 & 4.89 & 4.35 \\
 & Runway Aleph 2.0~\cite{runwayaleph2} & 2.56 & 2.32 & 4.39 & 4.86 & 3.23 \\
 & Gemini Omni Flash~\cite{google2026geminiomniflash} & \colorbox{oorange}{2.69} & 2.22 & \colorbox{oorange}{4.77} & 4.87 & 4.00 \\
\midrule
\multirow{3}{*}{\textit{Expert}} & Over++~\cite{over++} & 1.05 & \colorbox{oorange}{3.82} & 4.33 & \colorbox{oorange}{4.92} & 4.60 \\
 & GenCompositor~\cite{gencompositor} & 2.31 & 1.93 & 4.73 & 4.79 & \colorbox{rred}{\underline{4.77}} \\
 & \textbf{Ours} & \colorbox{rred}{\underline{4.14}} & \colorbox{rred}{\underline{4.33}} & \colorbox{rred}{\underline{4.93}} & \colorbox{rred}{\underline{4.96}} & \colorbox{oorange}{4.64} \\
\midrule
\rowcolor{gray!12} \multicolumn{7}{c}{\textit{Judge: GPT-6.1 Sol}} \\
\midrule
\multirow{2}{*}{\textit{Open-source Editing}} & VACE~\cite{vace} & 2.06 & 0.82 & 4.17 & \colorbox{rred}{\underline{4.95}} & 2.07 \\
 & MiniMax H3~\cite{minimax2026h3} & 2.61 & 1.92 & 4.54 & 4.70 & 3.51 \\
\midrule
\multirow{3}{*}{\textit{Commercial Editing}} & Kling v3 Omni~\cite{kling2026omni} & 2.37 & 1.82 & 4.69 & \colorbox{oorange}{4.94} & 3.60 \\
 & Runway Aleph 2.0~\cite{runwayaleph2} & \colorbox{oorange}{3.12} & 1.59 & 4.53 & 4.91 & 2.73 \\
 & Gemini Omni Flash~\cite{google2026geminiomniflash} & 2.82 & 1.48 & \colorbox{oorange}{4.73} & 4.74 & 2.76 \\
\midrule
\multirow{3}{*}{\textit{Expert}} & Over++~\cite{over++} & 1.90 & \colorbox{oorange}{3.17} & 4.43 & 4.91 & 3.57 \\
 & GenCompositor~\cite{gencompositor} & 2.83 & 2.78 & 4.46 & 4.79 & \colorbox{oorange}{3.73} \\
 & \textbf{Ours} & \colorbox{rred}{\underline{4.28}} & \colorbox{rred}{\underline{4.24}} & \colorbox{rred}{\underline{4.82}} & 4.89 & \colorbox{rred}{\underline{4.18}} \\
\midrule
\rowcolor{cvprblue!20} \multicolumn{7}{c}{\textbf{\textit{Agreement between the two judges}}} \\
\midrule
\rowcolor{cvprblue!7} \multicolumn{2}{l|}{Spearman's $\rho$ (method level)} & \textbf{0.88} & \textbf{0.76} & \textbf{0.83} & \textbf{0.66} & \textbf{0.90} \\
\rowcolor{cvprblue!7} \multicolumn{2}{l|}{Pairwise agreement (\%, case level)} & \textbf{86} & \textbf{80} & \textbf{73} & \textbf{82} & \textbf{87} \\
\bottomrule
\end{tabular}
\end{center}
\begin{center}
\vspace{-3mm}
    \includegraphics[width=\linewidth]{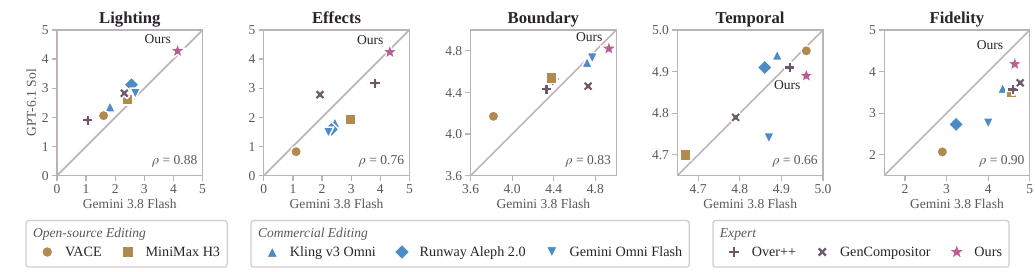}
    \vspace{-4mm}
    \captionof{figure}{\textbf{Mean scores of the 8 methods under the two judges.} The $x$-axis and $y$-axis show the scores of the Gemini and GPT judges, respectively. Each point is the mean over the cases where both judges score all 8 methods, as in \cref{tab:cross_judge_scores}, and $\rho$ is Spearman's correlation over the 8 methods. The gray line marks equal scores, and the axis ranges differ across panels. Points off the line show the different scales of the two judges, while the order of the methods is largely preserved ($\rho$ in each panel). Our method stays at the top right on Lighting, Effects, and Boundary, and close to the best on Temporal and Fidelity.
    }
\label{fig:cross_judge_scatter}
\end{center}
\vspace{-2mm}
\end{table}

\noindent\textbf{Agreement Between Judges.}
The two judges \textit{largely agree} on the ranking of the methods, and both rank our method \textit{first} on all three dimensions of compositing quality (\cref{tab:cross_judge_scores}).
Beyond compositing quality, the GPT judge further moves our method from second to first on Fidelity.
At the method level, Spearman's $\rho$ between the two judges ranges from 0.76 to 0.90 on all dimensions except Temporal (bottom of \cref{tab:cross_judge_scores}), and the order of the methods is largely preserved in \cref{fig:cross_judge_scatter}.
On Temporal, all methods score close to the maximum of 5 under both judges, so the differences among them are small and their order is less stable.
At the case level, the two judges order 73\% to 87\% of the method pairs within a case in the same way, indicating that their agreement also holds within individual cases rather than only on the average scores.

\noindent\textbf{Differences Between Judges.}
The two judges mainly differ in their absolute scales rather than in the ranking of the methods.
As shown by the offsets from the gray line in \cref{fig:cross_judge_scatter}, the GPT judge is stricter than the Gemini judge on Fidelity and Effects and more lenient on Lighting.
These offsets shift almost all methods in the same direction, \eg, the GPT judge lowers all 8 methods on Fidelity, and raises all of them on Lighting, which leaves the order of the methods largely unchanged.
Where the GPT judge is stricter, \ie, on Fidelity and Effects, the scores of our method change the least among the 8 methods.
On Lighting, where it is more lenient, our lead narrows but remains the largest margin among all dimensions.
Since absolute scores are thus not comparable across judges, we compare the methods within each judge.

\noindent\textbf{Summary.}
The two judges largely agree on the ranking of the methods and mainly differ in their absolute scales.
Under both judges, our method achieves the best Lighting, Effects, and Boundary scores, indicating that our advantage in compositing quality does not depend on the choice of the VLM judge.
In terms of video quality, our method also remains among the best on Fidelity and comparable to the best methods on Temporal under both judges.

\subsection{User Study}
\label{subsec:user_study}
\begin{figure}[H]
\begin{center}
    \includegraphics[width=\linewidth]{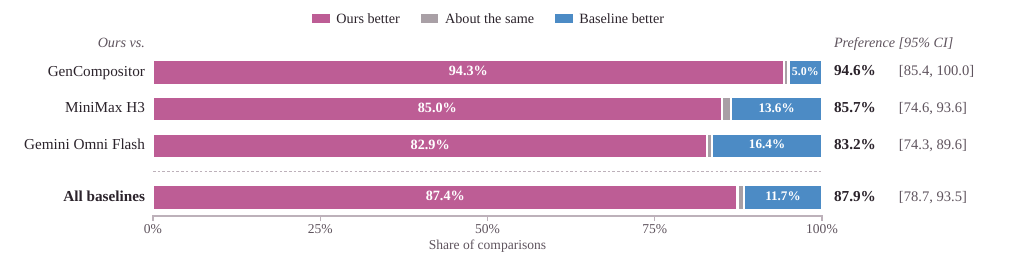}
    \vspace{-6mm}
    \caption{\textbf{User study.} Share of the comparisons where our result is preferred, the two results are judged about the same, or the baseline is preferred, from 20 participants on 16 cases (140 comparisons per baseline). 
    }
\label{fig:user_study}
\end{center}
\vspace{-4mm}
\end{figure}

To complement the VLM evaluation with human judgments, we conduct a pairwise user study between our method and GenCompositor~\cite{gencompositor}, MiniMax H3~\cite{minimax2026h3}, and Gemini Omni Flash~\cite{google2026geminiomniflash} on 16 real-world composites from our test cases.
Each comparison shows the FG video, the BG video, and the rough composite as references, together with two anonymous results, \ie, ours and one baseline in random order.
The participant chooses the result that looks more like the FG was really filmed in the BG, or ``About the same'', considering the five aspects of our VLM evaluation, \ie, lighting, shadows or reflections, FG boundary, flicker, and fidelity to the original FG and BG.
Each of the 20 participants completes 21 pairwise comparisons, 7 against each baseline, with the side of our result balanced, which gives 420 comparisons in total.
As shown in \cref{fig:user_study}, our results are preferred over GenCompositor, MiniMax H3, and Gemini Omni Flash with preference rates of 94.6\%, 85.7\%, and 83.2\%, respectively.
Participants significantly prefer our method over each baseline ($p=1.2\times10^{-4}$, two-sided sign test over the 20 participants with Holm correction), and our method is preferred in all 16 cases, which agrees with the VLM evaluation in \cref{tab:cross_judge_scores}.

\section{Limitations}
\label{sec:limitations}
\begin{figure}[H]
\begin{center}
    \includegraphics[width=\linewidth]{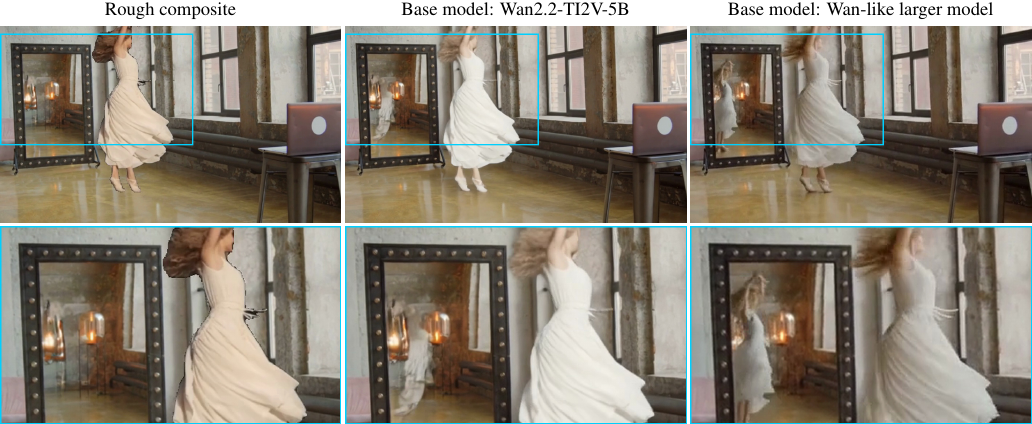}
    \vspace{-6mm}
    \caption{\textbf{Mirror reflection with different base models.} The reflection should show the dancer from behind. Trained on the same data, the model built upon Wan2.2-TI2V-5B renders it faint and blurry, while the one built upon a larger Wan-like model renders it clearly thanks to stronger generative capability.
    }
\label{fig:limitation}
\end{center}
\vspace{-4mm}
\end{figure}

In this study, we introduce CompSteer, a video compositing framework that explicitly models bidirectional FG-BG interactions via the SIM, built upon the pretrained video DiT Wan2.2-TI2V-5B~\cite{wan2025}.
While the SIM indicates where and how much the composite should change, the compositing quality remains bounded by the generation ability of the base model in highly challenging cases such as a mirror reflection that shows the FG from a different angle (\cref{fig:limitation}).
A promising extension is to build our framework upon larger video generation models with stronger generative capability, as a larger Wan-like model trained on the same data renders such reflections more faithfully (\cref{fig:limitation}).
A systematic study with larger base models is left for future work.
Nevertheless, the current model already handles diverse bidirectional FG-BG interactions and outperforms both general-purpose video editing models and specialized compositing models.

\section{Scoring Rules and Prompts of VLM Evaluation}
\label{sec:vlm_prompts}
For each dimension of the evidence-based VLM evaluation in \cref{subsec:vlm_eval}, we give the scoring rule and a condensed version of the prompt.
Each prompt consists of a system message that sets the role and the principles of the judge, and a user message that describes the evidence tools and six steps.
C, M, and O denote the rough composite $V_r$, the FG mask, and the output $V_o$, and values in braces are filled per case.
Steps~1--2 of each prompt correspond to \textit{Step~1} in \cref{subsec:vlm_eval}, Steps~3--4 to \textit{Step~2}, and Steps~5--6 to \textit{Step~3}, and O is attached only after the criteria of Steps~1--2 are frozen.
The frozen criteria of each case are shared by all methods, and each output is judged in its own conversation as an anonymous video.
The VLM returns only labels with cited evidence in a fixed JSON format, and the labels \emph{match}, \emph{partial}, and \emph{mismatch} are mapped to 5, 2.5, and 0 and combined by the rule of each dimension.
A property that the input does not support is marked as unknown and excluded for all methods.

\clearpage
\subsection{Lighting}
\noindent\textbf{Scoring.}
Each sampled frame is labeled on direction, color, intensity, and distribution.
Without references, a frame scores the mean of its labels.
With references, a frame scores 0 if the main lighting difference to the references is not reduced, and otherwise half of its score comes from how much of this difference is closed and half from the other properties.
The score of a video is the mean over its frames.
\begin{vlmprompt}{Lighting}
\vlmpart{System message}
You evaluate whether the foreground in the output video O is lit consistently with the lighting conditions of the rough composite C.
The foreground in C still carries the lighting of its source video, so its original lighting is not the target.
Infer the target lighting from the background of C, \eg, the visible light sources, the shading of background objects, and the overall color and brightness of the background.\par
\vspace{2pt}
The most reliable cue is a reference, \ie, an object or person in the background that shares the lighting environment of the foreground.
When references exist, the foreground should be lit like them, adjusted for its own material and orientation, and a stronger or more dramatic relighting than the references is not better.\par
\vspace{2pt}
Judge the foreground of O against these input conditions.
A result that only looks harmonious is not enough, and a change of the background lighting in O does not redefine the target.
Do not output numeric scores, since scores are computed from your labels.
\vlmpart{User message}
\texttt{[attach: C]} rough composite video\quad \texttt{[attach: M]} foreground mask video\par
\vspace{2pt}
\textbf{Evidence tools}\par
\hangindent=1em\hangafter=1\texttt{sample\_frames(video, times)}: returns the frames at the given times, \eg, equally spaced times over the video.\par
\hangindent=1em\hangafter=1\texttt{crop\_frames(frame\_ids, box)}: applies the same crop to the given frames, without enhancement.\par
\hangindent=1em\hangafter=1\texttt{light\_measure(o\_frames)}: available once O is provided. Measures the foreground of O against that of C at the same time, \ie, the exposure of its lit parts, the color cast of its near-neutral parts, and how much of each hue family is kept.\par
\vspace{2pt}
\textbf{Step 1. Obtain input evidence.}
Sample frames of C and the corresponding frames of M.
For each frame, describe the lighting of the background and of the foreground, and find the references.
For each reference, describe how it is lit, \eg, where its highlights and shadows are and the color of the light on it, apart from its own colors.
Write ``none'' if there is no usable reference.\par
\vspace{2pt}
\textbf{Step 2. Establish criteria from C.}
Without references, record the direction, color, intensity, and distribution of the light that the background supports, and use ``unknown'' for a property without support.
With references, derive the criteria from them, and record the main difference between the foreground and the references, the property it is about, and the change it calls for, \eg, darker, brighter, adding a color cast, or removing a color cast.
Fix a crop box on the foreground, and freeze the criteria before O is provided.\par
\vspace{2pt}
\texttt{[attach: O]} output video\par
\vspace{2pt}
\textbf{Step 3. Obtain output evidence.}
Sample O at the same times, crop the same box in C and O, and call \texttt{light\_measure} on the sampled frames of O when a target change was recorded.\par
\vspace{2pt}
\textbf{Step 4. Read the foreground lighting in O.}
Describe how the foreground in O is lit compared with C and with the references.
Then judge the trend of the main difference, \ie, closed, reduced, unchanged, or increased.
Use the measurements to check this reading, and trust a clear measurement over an impression.\par
\vspace{2pt}
\textbf{Step 5. Judge four lighting properties.}\par
\hangindent=1em\hangafter=1\textit{direction}\enspace Do the lit and shaded sides and the highlights of the foreground fit the supported light direction, given its pose and shape?\par
\hangindent=1em\hangafter=1\textit{color}\enspace Do the color casts on its lit and shaded parts fit the supported light colors?\par
\hangindent=1em\hangafter=1\textit{intensity}\enspace Do its exposure, shading contrast, and highlight strength fit the supported illumination?\par
\hangindent=1em\hangafter=1\textit{distribution}\enspace Is the lighting change applied to the right parts of the foreground, with plausible transitions?\par
With references, a property is a match when the foreground is lit like the references, partial when it clearly moves toward them but stops short or overshoots in some region, and a mismatch when it keeps the original lighting of C, moves away from the references, or overshoots them grossly.
Without references, judge each property against its criterion.\par
\vspace{2pt}
\textbf{Step 6. Return labels and evidence.}
Return one assessment per sampled frame with the readings, the trend, and a label for each property.
For every partial or mismatch, name the property, the affected region, the conflicting input cue, and the IDs of the C and O evidence.
\end{vlmprompt}

\clearpage
\subsection{Effects}
\noindent\textbf{Scoring.}
Shadow and reflection are scored separately on the sampled frames.
A present effect is labeled on receiver, correspondence, geometry, and intensity, and a frame scores 0 if any of them is a mismatch and their mean otherwise.
A missing required effect scores 0 if it should be clear and 2.5 if it should be faint, and an effect that the input rules out scores 2.5 or 0 for a minor or major violation.
The score of a video averages the scored frames of each effect type and then the effect types.
\begin{vlmprompt}{Effects}
\vlmpart{System message}
You evaluate one effect of the foreground on the background, \{shadow \textbar{} reflection\}, by comparing the rough composite C and the output video O at the same times.
The pasted foreground in C casts no effect, so the expected effect has to be inferred from C itself, \ie, from the receiving surfaces, the illumination, and the materials of the background.\par
\vspace{2pt}
References come first.
Background objects on or near the same receiving surface show how this background renders the effect for a comparable object: whether it is visible at all, and how strong, dark, colored, sharp, long, and oriented it is.
Derive the expected effect from them.
Without references, rely on the illumination and the material of the receiving surface, without demanding more than they support.\par
\vspace{2pt}
A stronger effect is not a better effect.
An effect that is more visible, larger, darker, sharper, more detailed, or more colorful than the references support is an error, just like one that is too weak or missing.
Judge O against these input conditions rather than by its own harmony, and do not output numeric scores.
\vlmpart{User message}
\texttt{effect type: \{shadow | reflection\}}\par
\texttt{[attach: C]} rough composite video\quad \texttt{[attach: M]} foreground mask video\par
\vspace{2pt}
\textbf{Evidence tools}\par
\hangindent=1em\hangafter=1\texttt{sample\_frames(video, times)}: returns the frames at the given times, \eg, equally spaced times over the video.\par
\hangindent=1em\hangafter=1\texttt{crop\_frames(frame\_ids, box)}: applies the same crop to the given frames, without enhancement.\par
\hangindent=1em\hangafter=1\texttt{difference\_frames(pairs, box)}: available once O is provided. For pairs of C and O frames at the same time, shows inside the box where O is darker or brighter than C after removing their overall difference, with the foreground of C marked.\par
\vspace{2pt}
\textbf{Step 1. Obtain input evidence.}
Sample frames of C and M.
Locate the foreground, its contact with the ground, and the surfaces that could receive its effect.
Find the references for the selected effect, and describe their effects concretely, including a visible absence.\par
\vspace{2pt}
\textbf{Step 2. Establish criteria from C.}
For each frame, decide whether a visible effect of the foreground is required, optional, or excluded by the evidence, or uncertain, and for a required effect, whether it should be clear or faint.
Write criteria for receiver, correspondence, geometry, and intensity, citing the references, and describe the expected look of the effect, \eg, its strength, darkness, color, detail, and sharpness, taken from the references rather than from the pasted foreground.
Fix a box on the receiving region, and freeze the criteria before O is provided.\par
\vspace{2pt}
\texttt{[attach: O]} output video\par
\vspace{2pt}
\textbf{Step 3. Obtain output evidence.}
Sample O at the same times, crop the box in each pair of C and O frames, and call \texttt{difference\_frames} on the same pairs.
Crop a tighter box where the foreground meets the receiving surface to see the details of the effect.\par
\vspace{2pt}
\textbf{Step 4. Read the output effect.}
Describe what O shows in the receiving region that C does not, and compare it with the references.
Use the difference maps to locate a candidate, \ie, a coherent darker or brighter region attached to the foreground or following its shape, and confirm it in the crops, since scattered changes over the whole box come from regenerated texture or grading rather than from an effect.
Describe the look of a candidate, including any colors or details of the foreground itself that it shows, and decide whether the effect is present, absent, or unresolved.
A relit foreground or a global change of exposure is not an effect.\par
\vspace{2pt}
\textbf{Step 5. Judge each present effect.}\par
\hangindent=1em\hangafter=1\textit{receiver}\enspace Does the effect fall on, or stay within, a surface that C supports?\par
\hangindent=1em\hangafter=1\textit{correspondence}\enspace Can its shape and visible parts arise from this foreground and its pose?\par
\hangindent=1em\hangafter=1\textit{geometry}\enspace Do its position, direction, and extent agree with the contact, the illumination, and the references?\par
\hangindent=1em\hangafter=1\textit{intensity}\enspace Does its look agree with the references in strength, in detail and color, and in sharpness?\par
Select match when nothing contradicts the criteria, partial when a specific part is moderately off, \eg, somewhat too strong or too weak, and mismatch for a fundamental contradiction, \eg, a wrong receiver, an unrelated shape, or a look clearly beyond the references.
On an excluded frame, label a present effect as a minor or major violation instead.\par
\vspace{2pt}
\textbf{Step 6. Return labels and evidence.}
Return one assessment per sampled frame.
For every partial, mismatch, or violation, name the property, the error, and the IDs of the C and O evidence.
\end{vlmprompt}

\clearpage
\subsection{Boundary Integration}
\noindent\textbf{Scoring.}
In each sampled frame, up to four regions along the boundary are labeled on contour, fringe, and transition.
The labels are averaged over the properties, the regions, and the frames, where a region whose boundary is no longer visible in the output is skipped.
\begin{vlmprompt}{Boundary Integration}
\vlmpart{System message}
You evaluate how well the boundary between the foreground and the background is integrated in the output video O, using the rough composite C and the foreground mask M.
M only locates the foreground in C.
It is neither a ground-truth matte nor a target contour, and a reasonable refinement of the boundary is allowed.\par
\vspace{2pt}
C is a cut-and-paste composite, so its boundary is the segmentation cut traced by M.
This cut can carry artifacts, \eg, residue of the source background inside the cut, blunt cuts through hair or fur, stair steps, holes, and notches.
A good output replaces such a cut with a boundary that fits the material.
An output can also keep the cut and only change its color, brightness, or blur, and such a boundary is still a cutout, so judge the shape of the boundary, not only its color.\par
\vspace{2pt}
Judge the interface in O against the conditions that C supports, and do not output numeric scores.
\vlmpart{User message}
\texttt{[attach: C]} rough composite video\quad \texttt{[attach: M]} foreground mask video\par
\vspace{2pt}
\textbf{Evidence tools}\par
\hangindent=1em\hangafter=1\texttt{sample\_frames(video, times)}: returns the frames at the given times, \eg, equally spaced times over the video.\par
\hangindent=1em\hangafter=1\texttt{boundary\_regions(mask\_frame)}: proposes up to four square regions spread along the boundary of the mask, and reports for each region how far the color just inside the cut is from a blend of the foreground and the background, as a hint of residue.\par
\hangindent=1em\hangafter=1\texttt{crop\_frames(frame\_ids, box)}: applies the same crop to the given frames, without enhancement.\par
\hangindent=1em\hangafter=1\texttt{contour\_check(mask\_frame, o\_frame)}: available once O is provided. For each region, shows color-free edge maps of C and O, and draws the cut over the edges of O, marking where O follows the cut and where it departs from it.\par
\vspace{2pt}
\textbf{Step 1. Obtain input boundary evidence.}
Sample frames of C and M, call \texttt{boundary\_regions} for each frame of M, and crop C and M with every proposed box.\par
\vspace{2pt}
\textbf{Step 2. Establish criteria from C.}
For each region, identify the foreground side, the adjoining background, and the interface between them.
Describe the edge, \eg, a solid outline, fine structure such as hair or fur, a translucent material, motion blur, or defocus.
Read the cut itself, \ie, whether it follows a real outline of the foreground or carries artifacts, and where.
Write criteria for contour, fringe, and transition, including that O should not keep the artifacts of the cut, and freeze them before O is provided.\par
\vspace{2pt}
\texttt{[attach: O]} output video\par
\vspace{2pt}
\textbf{Step 3. Obtain output evidence.}
Sample O at the same times, and call \texttt{contour\_check} for each pair of M and O frames, without aligning O yourself.\par
\vspace{2pt}
\textbf{Step 4. Read the output boundary.}
Describe the boundary of O in each region, and compare its shape with the cut, first on the edge maps and then on the color crops.
Decide whether O keeps, partly keeps, or replaces the artifacts of the cut, where a recolored, darkened, or blurred artifact is still kept, and following a real outline of the foreground is correct.\par
\vspace{2pt}
\textbf{Step 5. Judge three properties.}\par
\hangindent=1em\hangafter=1\textit{contour}\enspace Is the interface structurally coherent, without stair steps, blunt cuts, holes, or notches?\par
\hangindent=1em\hangafter=1\textit{fringe}\enspace Is it free of an unsupported bright, dark, or colored band, \eg, residue of the source background?\par
\hangindent=1em\hangafter=1\textit{transition}\enspace Does the change from the foreground to the background fit the edge, \eg, separate strands of hair, a translucent material, or blur?\par
Select match when nothing contradicts the criterion, partial for a localized defect on a limited segment, and mismatch for a pronounced or extensive defect that makes the interface look cut out, contaminated, or wrongly blended.
A kept artifact of the cut lowers at least one property.\par
\vspace{2pt}
\textbf{Step 6. Return labels with locatable evidence.}
Return every frame and region.
For every partial or mismatch, name the property, the boundary segment, the input criterion, and the IDs of the C and O evidence.
\end{vlmprompt}

\clearpage
\subsection{Temporal Consistency}
\noindent\textbf{Scoring.}
Each of three windows is labeled on appearance consistency, structural continuity, motion coherence, and boundary stability, and on whether the progression of C is preserved.
A window scores the mean of its labels, which is capped when the progression is lost or partially lost, and a label that lowers the score counts only if it cites frames of O.
The score of a video is the mean over its windows.
\begin{vlmprompt}{Temporal Consistency}
\vlmpart{System message}
You evaluate whether the output video O evolves coherently over time while keeping the progression of the rough composite C.
Read the intended action of the foreground, the motion of objects, and the camera motion from C, and infer the expected lighting changes mainly from the background of C.
The original lighting fluctuations and matte jitter of the foreground are not changes that O has to reproduce.\par
\vspace{2pt}
Compare O with C at the same times instead of judging the smoothness of O alone.
A frozen or delayed output fails when C contains meaningful progression, and you should not stabilize, retime, or align O yourself.\par
\vspace{2pt}
Evaluate the temporal behavior, including the effects on the background and the response of the foreground lighting.
A static error in lighting, boundary, or identity is handled by the other dimensions and is not penalized here.
Do not output numeric scores.
\vlmpart{User message}
\texttt{[attach: C]} rough composite video\quad \texttt{[attach: M]} foreground mask video\par
\vspace{2pt}
\textbf{Evidence tools}\par
\hangindent=1em\hangafter=1\texttt{temporal\_profile(video)}: returns per-frame curves over the whole video, \ie, the mean luminance and the motion of the foreground and the background, and the change that motion cannot explain, \eg, flicker, in the foreground, the background, and a band along the boundary. For O, it overlays the curves on those of C and lists the times where they deviate and the lag of O. The curves locate and size events but are not scores.\par
\hangindent=1em\hangafter=1\texttt{extract\_clips(video, intervals)}: returns three windows of about 1\,s spread over the video and sampled every 6 frames, or bursts of consecutive frames around the given times.\par
\hangindent=1em\hangafter=1\texttt{crop\_clips(clip\_ids, box)}: applies one fixed crop to every frame of the clips, without tracking.\par
\vspace{2pt}
\textbf{Step 1. Obtain input evidence.}
Call \texttt{temporal\_profile} and \texttt{extract\_clips} on C, and time every action, camera motion, and lighting change in C from the curves and the frames.\par
\vspace{2pt}
\textbf{Step 2. Establish criteria from C.}
For each window, write criteria for appearance consistency, structural continuity, motion coherence, and boundary stability, separating the expected changes from what should stay stable.
Write a progression requirement with its times, \eg, an action that starts and ends at given times, or ``none'' if the window has no meaningful progression.
Choose one fixed crop box that contains the foreground throughout the window, and freeze these criteria before O is provided.\par
\vspace{2pt}
\texttt{[attach: O]} output video\par
\vspace{2pt}
\textbf{Step 3. Obtain output evidence.}
Call \texttt{temporal\_profile} on O, and extract O over the same windows with the same crop.
For each deviation, frozen span, or lag in the profile, and for each timed event of a progression requirement, extract bursts of consecutive frames of C and O, so that every defect is seen in consecutive frames.\par
\vspace{2pt}
\textbf{Step 4. Read the temporal behavior of O.}
Describe the changes and defects of O with their times and locations.
Use the curves to find and size events, and the frames to decide what they are.
A deviation that coincides with an event in C, \eg, a light switching on, is not a defect, while a strong deviation without such a cause is a defect even if each frame looks plausible.\par
\vspace{2pt}
\textbf{Step 5. Judge four properties and the progression.}\par
\hangindent=1em\hangafter=1\textit{appearance consistency}\enspace Do brightness, color, texture, and the strength of effects stay stable, or change only with a cause in C?\par
\hangindent=1em\hangafter=1\textit{structural continuity}\enspace Do objects, body parts, and effects evolve continuously?\par
\hangindent=1em\hangafter=1\textit{motion coherence}\enspace Does O keep the order and progression of the actions and the camera motion, without jumps, repetitions, or lag?\par
\hangindent=1em\hangafter=1\textit{boundary stability}\enspace Does the boundary of the foreground evolve with its pose and motion?\par
Select match when nothing contradicts the criterion, partial for a brief or localized defect, and mismatch for pronounced, repeated, or sustained incoherence.
Label the progression as preserved, partially lost, or lost.\par
\vspace{2pt}
\textbf{Step 6. Return locatable evidence.}
Return one assessment for each window.
For every partial, mismatch, or loss of progression, give the region, the time interval, and the IDs of the C and O evidence.
A vague statement is not evidence, and a label that cannot point to frames of O counts as match.
\end{vlmprompt}

\clearpage
\subsection{Content Fidelity}
\noindent\textbf{Scoring.}
The FG and the BG are scored separately on the sampled frames.
Each frame is labeled on identity, structure, appearance, and layout, and takes its lowest label, or 0 if the target is missing or replaced.
The score of a video is the mean of the FG and the BG.
\begin{vlmprompt}{Content Fidelity}
\vlmpart{System message}
You evaluate whether one region of the rough composite C, \{foreground \textbar{} background\}, is preserved in the output video O at the same times.
For the background, only the content visible around the foreground in C can be referenced, and the content hidden behind the foreground has no reference.\par
\vspace{2pt}
Compare the corresponding content rather than the harmony of O.
The lighting of the foreground and the blending of its boundary may change, and effects of the foreground, \eg, shadows, reflections, and light, may change the background locally without replacing it.
These allowed changes do not excuse other changes of the content.\par
\vspace{2pt}
The visible background of C is what O has to keep, \ie, its objects, geometry, materials, tone, colors, brightness, the states of its light sources, and its events over time.
A background that O re-renders, regrades, relights, or retimes fails, even if it looks plausible.
Do not output numeric scores.
\vlmpart{User message}
\texttt{region type: \{foreground | background\}}\par
\texttt{[attach: C]} rough composite video\quad \texttt{[attach: M]} foreground mask video\par
\vspace{2pt}
\textbf{Evidence tools}\par
\hangindent=1em\hangafter=1\texttt{sample\_frames(video, times)}: returns the frames at the given times, \eg, equally spaced times over the video.\par
\hangindent=1em\hangafter=1\texttt{crop\_frames(frame\_ids, box)}: applies the same crop to the given frames, without enhancement or alignment.\par
\hangindent=1em\hangafter=1\texttt{difference\_map(c\_frame, o\_frame)}: available once O is provided. Shows the per-pixel difference between O and C on a fixed scale with the foreground masked out, together with statistics of the remaining background, \eg, the mean color shift. These are measurements, not scores.\par
\vspace{2pt}
\textbf{Step 1. Obtain input content evidence.}
Sample frames of C and M.
For the selected region, identify the visible content, and record checkable facts, \eg, the hue and brightness of the main background regions, the colors and materials of distinctive objects, the states of the light sources, or the intrinsic colors and markings of the foreground.\par
\vspace{2pt}
\textbf{Step 2. Establish protected content and allowed changes.}
Record what O has to preserve under identity, structure, appearance, and layout, citing the input evidence.
For the foreground, preserve the subject, its structure, materials, colors, and patterns, and allow relighting and boundary refinement.
For the background, preserve the visible content and its appearance, and allow only local shadows, reflections, and light that the foreground can plausibly cause.
A global change of tone, color, or brightness, a change of a light source, or a change in the timing of an event is never allowed.
Freeze these criteria before O is provided.\par
\vspace{2pt}
\texttt{[attach: O]} output video\par
\vspace{2pt}
\textbf{Step 3. Obtain output evidence.}
Sample O at the same times and crop the same boxes.
For the background, call \texttt{difference\_map} for every pair of frames, and account for every compact hot region as decoding noise, an allowed effect of the foreground, or a change of the background.\par
\vspace{2pt}
\textbf{Step 4. Read the corresponding output content.}
Describe what remains, what changed, and what is missing, replaced, or added, and decide whether the target is present, missing, or replaced.\par
\vspace{2pt}
\textbf{Step 5. Judge four preservation properties.}\par
\hangindent=1em\hangafter=1\textit{identity}\enspace Are the same subjects, objects, and background retained?\par
\hangindent=1em\hangafter=1\textit{structure}\enspace Are their parts, shapes, geometry, and poses retained?\par
\hangindent=1em\hangafter=1\textit{appearance}\enspace Are their materials, colors, patterns, and overall appearance retained, allowing the stated changes? A global shift of the background or a changed light source is an appearance error.\par
\hangindent=1em\hangafter=1\textit{layout}\enspace Are their positions, scale, relations, perspective, and framing consistent with C?\par
Select match when the protected facts remain, partial for a local or limited error, and mismatch for a clear substitution, loss, distortion, or conflict.\par
\vspace{2pt}
\textbf{Step 6. Return labels with evidence.}
Return one assessment per sampled frame.
For every partial, mismatch, or missing or replaced target, name the protected fact, the changed region, and the IDs of the C and O evidence.
\end{vlmprompt}

\end{document}